%% file: main.tex
\documentclass[10pt]{article} 
\usepackage[preprint]{tmlr}

\input{math_commands.tex}

\usepackage{placeins}
\usepackage{algorithmic,algorithm}
\usepackage{subfig}

\usepackage{hyperref}
\usepackage{url}

\usepackage{bbm,tcolorbox}
\usepackage{amsmath,amssymb,amsthm,graphicx,booktabs,amsfonts,amssymb,bm,accents,dsfont}

\theoremstyle{plain}
\newtheorem{theorem}{Theorem}[section]
\newtheorem{proposition}[theorem]{Proposition}
\newtheorem{lemma}[theorem]{Lemma}

\theoremstyle{definition}
\newtheorem{definition}[theorem]{Definition}
\newtheorem{assumption}[theorem]{Assumption}
\theoremstyle{remark}
\newtheorem{remark}[theorem]{Remark}

\def\nnil{\nil}
\newcounter{prob}
\newenvironment{prob}[1][\nil]{%
	\def\tmp{#1}
	\equation
	\ifx\tmp\nnil
		\refstepcounter{prob}
		\tag{P\Roman{prob}}
	\else
		\tag{\tmp}
	\fi
	\aligned%
}{%
	\endaligned\endequation%
}

\title{Pointwise Resilient Learning}

\author{
    \name Amanda Igwe, Ignacio Boero, and Alejandro Ribeiro \\
    \addr Department of Electrical and Systems Engineering \\
    University of Pennsylvania \\
    \email \{amandani, iboero, aribeiro\}@engineering.upenn.edu
}

\def\month{MM}  
\def\year{YYYY} 
\def\openreview{\url{https://openreview.net/forum?id=XXXX}} 

\begin{document}
\maketitle
\input{1.Abstract}

\input{2.Introduction}

\input{3.Problem_Formulation}
\input{4.Resilience}

\input{5.Parameterization}
\input{9.Appendix_algo}

\section{Experiments}
\label{sec:experiments}
\input{6.Experiments}

\section{Conclusion}

In this work, we introduced Pointwise Resilient Learning (PWR), an optimization framework that jointly minimizes expected loss while enforcing per-sample loss constraints. Unlike traditional empirical risk minimization (ERM), which prioritizes aggregate performance, PWR explicitly accounts for the behavior of individual samples by allowing pointwise requirements to be relaxed when they are infeasible or too costly to satisfy.

Our experiments on diverse datasets, including UTKFace, Bike Sharing, and ORCA, demonstrate that PWR can reduce upper-tail losses compared to ERM while introducing a trade-off in average performance. As the resilience strength increases, greater emphasis is placed on high-loss examples, resulting in lower tail risk at the cost of a moderate increase in mean loss. This provides a controllable mechanism for selecting the desired balance between average performance and controlling the tail loss.

We further show that these changes in the loss distribution translate into meaningful task-level behavior. On UTKFace, PWR reduces large age-prediction errors on samples with the highest ERM losses. On ORCA, several PWR settings achieve improved preference accuracy while reducing upper-tail loss, and on Bike Sharing, tail improvements are particularly pronounced during off-peak periods. These results suggest that explicitly controlling pointwise losses can be useful when the distribution of errors, rather than average performance alone, is important.

\noindent
\textbf{Limitations.} 
The loss threshold and penalty strength require selection, and finite
slack penalties do not guarantee satisfaction of the nominal threshold
on every example. Empirical improvements are not uniform across
datasets or subgroups. Prioritizing high-loss examples can also
emphasize corrupted labels.

\bibliography{references}
\bibliographystyle{tmlr}

\appendix
\input{7.Appendix_Proofs}

\input{8.Appendix_experiments}
\end{document}

%% file: math_commands.tex
\usepackage{amsmath,amsfonts,bm}

\def\eqref#1{equation~\ref{#1}}

\def\1{\bm{1}}

\DeclareMathAlphabet{\mathsfit}{\encodingdefault}{\sfdefault}{m}{sl}
\SetMathAlphabet{\mathsfit}{bold}{\encodingdefault}{\sfdefault}{bx}{n}



%% file: 1.Abstract.tex
\begin{abstract}  Standard learning approaches grounded in Statistical Risk Minimization (SRM) optimize overall expected performance, but provide limited safeguards against worst-case or per-sample losses, especially under label noise or input corruption. We propose \emph{Pointwise Resilient Learning} (PWR), a framework that enforces per-sample loss thresholds as constraints while jointly minimizing the expected loss. Each training example is constrained to incur a loss below a user-defined limit. To accommodate infeasible instances, we introduce adaptive slack variables to relax individual constraints. By penalizing the norm of these slack variables, we can control the trade-off between the expected performance and enforcing per-sample constraints.
We evaluate PWR on age regression, bike rental demand regression, and direct preference optimization. Across these settings, PWR shows improved robustness to noise and enhanced tail performance with a trade-off in average performance.
\end{abstract}

%% file: 2.Introduction.tex
\section{Introduction}

Machine learning models are increasingly deployed in settings where the consequences of individual prediction errors can be severe. In applications such as healthcare~\citep{beam2018big,gulshan2016development}, autonomous systems~\citep{bojarski2016end,paterson2025safety}, and automated decision-making~\citep{ribeiro2016should}, a model may be unacceptable even if only a small number of inputs are handled poorly. This makes it important to look beyond aggregate measures of performance and ask how reliably the model behaves on individual examples.

The standard learning paradigm, Statistical Risk Minimization (SRM), typically approximated through Empirical Risk Minimization (ERM), optimizes an aggregate objective by minimizing the average loss over a dataset~\citep{vapnik2013nature,shalev2014understanding}. While effective at improving average performance, ERM provides no direct guarantees on the loss incurred by individual samples. As a result, models trained via ERM may assign disproportionately high loss to a small number of inputs, as long as these examples do not heavily influence the overall average.

These concerns motivate a shift toward more fine-grained control over the learning process. A growing body of work has explored objectives and constraints that go beyond average risk, including group-based fairness constraints~\citep{agarwal2018reductions,kearns2018preventing}, adversarial robustness~\citep{madry2017towards}, and risk-averse or safety-constrained learning~\citep{achiam2017constrained,holland2024robust,kim2025generating}. However, many of these approaches operate at the level of population subgroups, distributional neighborhoods, tail-risk aggregates, or worst-case perturbations, rather than directly enforcing reliability constraints for each training example.

(C1) We propose Pointwise Resilient Learning (PWR), a constrained learning framework for controlling per-sample losses while retaining expected-loss minimization. The starting point is a pointwise constrained learning problem in which each example is required to incur loss below a prescribed tolerance. This formulation targets a stronger notion of reliability than average-risk minimization: a predictor should not only perform well on average, but should also avoid large losses on individual samples whenever doing so is feasible. Even in domains with some inherent label noise or ambiguity, most examples should be learnable to within a reasonable tolerance. By enforcing this explicitly during training, we aim to reduce the prevalence of high-loss outliers, improve robustness to mislabeled examples, and promote more uniform performance across the dataset, while retaining the benefits of data-driven learning through the minimization of the overall average loss.

(C2) We relax the pointwise constraints according to how much they cost the learning objective. Naturally, enforcing strict constraints on every data point can render the problem infeasible, particularly in the presence of noise or conflicting labels. Following resilient constrained learning~\citep{NEURIPS2023_e32349fe}, we allow each constraint to be violated by a sample-dependent slack whose size is penalized by a convex cost. This relaxation enables graceful degradation when the data is imperfect. We show that the optimal dual multipliers measure how sensitive the expected loss is to each pointwise relaxation, that the learned relaxation is an equilibrium between this sensitivity and the marginal relaxation cost, and we give the multipliers in closed form for quadratic and linear costs.

(C3) We derive a practical algorithm with an approximation guarantee. Because each constraint has its own slack, the slack can be eliminated in closed form, which gives a primal--dual algorithm with one multiplier per training sample. We bound the gap between the parameterized empirical problem and the population problem in terms of approximation and estimation errors; this bound does not require convexity of the parameterization.

(C4) We evaluate PWR on age regression (UTKFace), demand regression (Bike Sharing), and direct preference optimization of a language model (ORCA). Across these domains, PWR lowers upper-tail losses and maximum training losses relative to ERM at a modest cost in mean loss, and is competitive with CVaR-based distributionally robust optimization. These tail reductions translate into smaller large age-prediction errors on UTKFace and higher preference accuracy on ORCA. Ultimately, our results highlight the value of treating learning as not just an expected optimization problem, but one where the cost of individual errors truly matters.
\subsection{Related Work}
\textbf{Constrained Learning.} Constrained learning extends standard risk minimization by optimizing a primary
objective subject to requirements that encode properties such as fairness,
robustness, safety, or invariance
~\citep{chamon2021probablyapproximatelycorrectconstrained,
elenter2022lagrangiandualityapproachactive}. This framework provides a natural
way to incorporate application-specific requirements into learning and admits
practical primal dual algorithms with generalization guarantees under suitable
conditions. A central difficulty in constrained learning is that constraint levels may be
difficult to specify a priori. Constraints that are too strict can make the
problem infeasible, whereas loose constraints may fail to enforce the desired
behavior. Resilient constrained learning ~\citep{NEURIPS2023_e32349fe} addresses this issue by allowing the
constraints to be relaxed while penalizing the magnitude of the relaxation. The resulting optimization balances the benefit
obtained from relaxing a constraint against the cost of deviating from its
original specification.

\textbf{Feasible Learning}. A related approach is feasible learning
~\citep{ramirez2025feasiblelearning}, which considers learning through
per-sample loss requirements and seeks a predictor satisfying these
requirements almost everywhere. In contrast to standard risk minimization,
the emphasis is placed on feasibility rather than on optimizing an aggregate
loss once the requirements are satisfied. Its resilient variant (RFL) relaxes
the per-sample requirements with slacks penalized by their squared norm, which is
equivalent to minimizing a clamped and squared loss. 

PWR builds on both perspectives. Similar to feasible learning, we impose
requirements directly on individual sample losses rather than only on
aggregate quantities. At the same time, following the resilient constrained
learning viewpoint, we allow these requirements to be relaxed when strict
pointwise feasibility is unattainable. The key distinction is that PWR jointly
optimizes expected loss and sample-dependent constraint relaxations. Thus, rather than treating feasibility, or the relaxation cost as in RFL, as the sole
objective, or relaxing a small collection of aggregate constraints, PWR learns how much individual
pointwise requirements should be relaxed while retaining the standard
expected-risk objective.

\textbf{DRO.} Distributionally robust optimization (DRO) minimizes the worst-case expected
loss over a set of distributions close to the training distribution, rather
than the average loss. Group DRO ~\citep{sagawa2020distributionally}
minimizes the worst loss over predefined groups, but it requires group
annotations for every training sample, which are not available in our
setting. CVaR DRO ~\citep{rockafellar2000optimization, duchi2021learning,
levy2020large} removes this requirement by minimizing the average loss over
the worst $\gamma$ fraction of samples, which protects any subpopulation of at
least that size without knowing it in advance.

Like PWR, CVaR DRO focuses on high-loss samples without group information.
However, it controls only the average loss in the tail, so individual samples
may still violate a desired loss level, and the tail fraction $\gamma$ is
fixed in advance. PWR instead imposes a requirement on every sample and
learns how much each one should be relaxed.

%% file: 3.Problem_Formulation.tex
\section{Pointwise Resilient Learning}
Let $(\bm{x},y)$ be samples drawn from an unknown distribution $\mathcal{D}$ on $\mathcal{X}\times\mathcal{Y}$, and let
$f:\mathcal{X}\rightarrow\mathcal{Z}$ denote a predictor selected from a hypothesis class $\mathcal{F}$ and evaluated through a loss function
$\ell(f(\bm{x}),y)$. The loss is bounded by $B$, $\ell : \mathcal{Z} \times \mathcal{Y} \rightarrow [-B,B]$. Throughout, functions of $(\bm{x},y)$ are measurable, and inequalities between them hold $\mathcal{D}$-almost everywhere (a.e.).
We enforce a constraint on the loss of every sample, by introducing an allowable tolerance $\rho\ge 0$, yielding
\begin{prob}[P]\label{eq:rho-constraint}
P^{\star}(0) = & \min_{f \in\mathcal{F}}  \quad
\mathbb{E}_{(\bm{x}, y) \sim \mathcal{D}} \left[ \ell(f(\bm{x}), y) \right]\\
& \text{s.t.} \quad
\ell(f(\bm{x}), y) \leq \rho, \quad \text{for } \mathcal{D}\text{-almost every } (\bm{x}, y)
\end{prob}
We write $\min$ for brevity and use the convention that the optimal value of an infeasible problem is $+\infty$. The constraint in \eqref{eq:rho-constraint} enforces uniform pointwise control of the loss relative to~$\rho$,  
while the objective retains the expected-loss minimization criterion. However, strict pointwise constraints may be infeasible in realistic datasets. Label noise, ambiguous inputs, conflicting samples, and limited model capacity can make it impossible to satisfy a fixed threshold for every sample.

%% file: 4.Resilience.tex
\subsection{Perturbed Pointwise Learning}
To account for infeasible pointwise requirements, we introduce a nonnegative relaxation function \(u\in\mathcal U\), where \(u:\mathcal X\times\mathcal Y\to\mathbb R_+\), which serves as a sample-dependent relaxation of the constraint. Formally, \(\mathcal U := \{u:\mathcal X\times\mathcal Y\to\mathbb R_+ \text{ measurable and bounded}\}\), the nonnegative elements of \(L^\infty(\mathcal D)\), so that all expectations below are well defined, and \(P^\star:\mathcal U\to\mathbb R\cup\{+\infty\}\). The constraint in \eqref{eq:rho-constraint} then becomes

\begin{prob}[$\textup{P}_u$]\label{PWR_u}
    P^{\star}(u) = \min_{ f \in \mathcal{F}} \quad &
    \mathbb{E}_{(\bm{x}, y) \sim \mathcal{D}} \left[ \ell(f(\bm{x}), y) \right] \\
    \text{s.t.} \quad &
    \ell(f(\bm{x}), y) \leq \rho + u(\bm{x}, y), \quad \text{for } \mathcal{D}\text{-almost every } (\bm{x}, y)
\end{prob}

The function \(u\) specifies how much each pointwise constraint is relaxed. If \(u(\bm{x},y)=0\), the original tolerance \(\rho\) is enforced at \((\bm{x},y)\). If \(u(\bm{x},y)>0\), the constraint is relaxed by \(u(\bm{x},y)\). Thus, \(P^\star(u)\) is the optimal value of the learning problem under a prescribed pointwise relaxation. Since larger relaxations make the feasible set larger, \(P^\star(u)\) is nonincreasing in \(u\): relaxing constraints cannot make the optimal expected loss worse. The central question is therefore not whether relaxation can help, but how much relaxation should be allowed.\\

\subsubsection{Convexity of the Perturbed Problem}
We now introduce conditions under which the value function \(P^\star(u)\) has a useful sensitivity interpretation. This is needed because the relaxation \(u\) determines the strictness of the pointwise constraints. To choose \(u\), we need to understand how the optimal value changes when \(u\) changes.

\begin{assumption}\label{ass:convexity}
    The hypothesis class \(\mathcal F\) is convex, and the loss \(\ell(\cdot,y)\) is convex in its first argument for every \(y\); hence \(f\mapsto\ell(f(\bm{x}),y)\) is convex for every \((\bm{x},y)\). This is further discussed in Appendix~\ref{proof:convexityofproblem}.
\end{assumption}
Under this assumption, the relaxed pointwise learning problem \eqref{PWR_u} is convex for fixed \(u\). Moreover, the constraint is jointly convex in \((f,u)\), so the value function \(P^\star(u)\) is convex as a function of the relaxation (Appendix~\ref{proof:convexityofproblem}; \cite[Sec.~5.6.1]{boyd2004}). Convexity allows us to describe the sensitivity of \(P^\star(u)\) using subgradients.

\begin{definition}[Subdifferential]
        Let \(P^\star:\mathcal U\to\mathbb R\cup\{+\infty\}\) be a convex value function, and let \(u\in\mathcal U\) with \(P^\star(u)<\infty\). The subdifferential of \(P^\star\) at \(u\), denoted \(\partial P^\star(u)\), is the set of integrable functions \(g\) such that
    \[
        P^\star(v)
        \geq
        P^\star(u)
        +
        \langle g, v-u\rangle
        \quad
        \text{for all } v\in\mathcal U .
    \]
    where,
    \[
        \langle g,v-u\rangle
        =
        \mathbb E_{(\bm{x},y)\sim \mathcal D}
        \left[
            g(\bm{x},y)\big(v(\bm{x},y)-u(\bm{x},y)\big)
        \right].
    \]

    Because \(v\) ranges over the nonnegative relaxations \(\mathcal U\) only, this is the subdifferential of \(P^\star\) relative to \(\mathcal U\); we use the same definition for any convex function on \(\mathcal U\), in particular for the relaxation cost \(h\) of Section~\ref{sec:resilient_pointwise}. Any \(g\in\partial P^\star(u)\) is called a subgradient of \(P^\star\) at \(u\). If \(u\) is bounded away from zero and \(P^\star\) is differentiable at \(u\), then the subdifferential contains at most one element, namely the derivative of \(P^\star\) at \(u\); at relaxations that vanish on a set of positive probability, which is the typical situation here, \(\partial P^\star(u)\) is in general not a singleton.
\end{definition}

Elements of \(\partial P^\star(u)\) describe how sensitive the optimal expected loss is to changes in the pointwise relaxation. Since increasing \(u\) relaxes the constraints, the value function is nonincreasing, and its subgradients are nonpositive.

\subsubsection{Duality of the Perturbed Problem}

The relaxed pointwise learning problem in \eqref{PWR_u}
contains constraints, and directly solving this optimization problem is typically intractable. The standard solution is
to solve it in the dual domain \cite[Ch.~5]{boyd2004}. This converts the problem from a constrained problem to an unconstrained one.
We introduce the set of nonnegative dual multipliers $\Lambda_+ := \left\{ \lambda : \mathcal{X}\times\mathcal{Y} \to \mathbb{R}_{\ge 0} \text{ integrable} \right\}$.
For \(\lambda \in \Lambda_+\), and fixed \(u\), consider the Lagrangian
\begin{align*}
    \mathcal{L}(f,\lambda;u)
    = &
    \mathbb{E}[\ell(f(\bm{x}),y)]
    +
    \int_{\mathcal{X}\times\mathcal{Y}} \lambda(\bm{x},y)\big(\ell(f(\bm{x}),y)-\rho-u(\bm{x},y)\big)\, d\mathcal{D}(\bm{x},y) \\
    = &
    \mathbb{E}\left[
        \ell(f(\bm{x}),y)
        +
        \lambda(\bm{x},y)\big(\ell(f(\bm{x}),y)-\rho-u(\bm{x},y)\big)
    \right].
\end{align*}
The dual value is obtained by first minimizing this expression over the primal variable and then maximizing over all nonnegative multipliers,
\[
    D^\star(u)
    = \sup_{\lambda \in \Lambda_+}\; \inf_{f\in\mathcal F}\; \mathcal{L}(f,\lambda;u).
\]

By weak duality, the dual value is always a lower bound on the primal value, so we know that
\[
    D^\star(u) \le P^\star(u).
\]
The difference \(P^\star(u) - D^\star(u)\) is called the duality gap, and a zero gap is what allows us to solve the primal problem through the dual problem.

To eliminate the duality gap, we need an interior feasible point, and this is introduced through the standard Slater condition.
\begin{assumption}[Slater's condition]\label{slater}
    For the fixed relaxation \(u\), there exist a function \(f \in \mathcal{F}\) and a margin \(\delta>0\) such that
    \[
        \ell(f(\bm{x}),y) \le \rho + u(\bm{x},y) - \delta
        \quad \mathcal D\text{-a.e.}
    \]
\end{assumption}

The uniform margin \(\delta\) places the constraint function \(\ell(f(x),y)-\rho-u\) in the interior of the cone of nonpositive functions of \(L^\infty(\mathcal D)\). Together with Assumption~\ref{ass:convexity} and the finiteness of \(P^\star(u)\) (which follows from \(\ell\ge -B\)), it implies strong duality for the dual problem posed over the full dual space of \(L^\infty(\mathcal D)\), with a maximizing multiplier in that space \citep[Sec.~8.6, Thm.~1]{luenberger1969optimization}. In infinite dimensions this dual space is larger than \(L^1(\mathcal D)\): it also contains finitely additive measures without a density. This therefore does not by itself give strong duality for \(D^\star(u)\), whose multipliers are restricted to integrable functions. When an integrable optimal multiplier \(\lambda^\star\in\Lambda_+\) exists, the restricted dual is attained and
\[
    P^\star(u) = D^\star(u).
\]
Whenever we write \(\lambda^\star\in\Lambda_+\) below, we assume that such a multiplier exists. For the resilient problem, Lemma~\ref{lem:explicit_multiplier} supplies one under the conditions stated there. For the empirical problem of Section~\ref{sec:empirical_approximation}, which has finitely many constraints, the issue does not arise.

\begin{proposition}[Dual Multiplier in subdifferential] \label{prop:lagrange_sub}
    Suppose strong duality holds for \eqref{PWR_u}, and the dual problem is attained by a multiplier \(\lambda^\star\in\Lambda_+\). Then
    \[
        -\lambda^\star \in \partial P^\star(u).
    \]

    Proof is in appendix \ref{proof:lagrangiansubdiff}
\end{proposition}

Proposition~\ref{prop:lagrange_sub} shows that the optimal multiplier \(\lambda^\star(\bm{x},y)\) measures the sensitivity of the optimal value to the pointwise relaxation at \((\bm{x},y)\). Large multipliers correspond to constraints whose relaxation has a large marginal effect on the optimal value.

\subsection{Resilient Pointwise Learning}
\label{sec:resilient_pointwise}

Relaxing pointwise constraints can improve the learning objective, but excessive relaxation weakens the reliability requirement. We therefore introduce a relaxation cost \(h:\mathcal U\to\mathbb R_+\) that penalizes the amount of slack assigned to the pointwise constraints. We assume that \(h\) is convex, normalized so that \(h(0)=0\), and nondecreasing with the size of the relaxation, i.e., \(u\le v\) a.e.\ implies \(h(u)\le h(v)\). We do not require \(h\) to be differentiable. Two choices we use are the quadratic cost \(h(u)=\tfrac{\alpha}{2}\,\mathbb E_{\mathcal D}[u(\bm{x},y)^2]\) and the linear cost \(h(u)=\alpha\,\mathbb E_{\mathcal D}[u(\bm{x},y)]\). Both are \emph{separable}, \(h(u)=\mathbb E_{\mathcal D}[\tilde h(u(\bm{x},y))]\), with \(\tilde h(s)=\tfrac{\alpha}{2}s^2\) and \(\tilde h(s)=\alpha s\), respectively; in general we call \(h\) separable if it has this form for a convex, nondecreasing \(\tilde h:\mathbb R_+\to\mathbb R_+\) with \(\tilde h(0)=0\). Their empirical versions are given in Section~\ref{sec:empirical_approximation}. The role of \(h\) is to balance two opposing effects. Increasing \(u\) makes the constraints easier to satisfy and may decrease the optimal expected loss \(P^\star(u)\). At the same time, increasing \(u\) incurs a larger relaxation cost \(h(u)\). Pointwise resilient learning chooses \(u\) at the equilibrium between these two effects.

We say that \(u^\star\) is a pointwise resilient equilibrium if
\[
    \partial h(u^\star)\,\cap\,\big(-\partial P^\star(u^\star)\big)\neq\emptyset .
\]

This condition states that the marginal cost of increasing the relaxation equals the marginal improvement obtained by loosening the pointwise constraints. Thus, \(u^\star\) identifies the relaxation level that balances average performance and pointwise reliability.

This condition is sufficient for \(u^\star\) to solve
\[
    R^\star = \min_{u\in\mathcal U}\;\big\{P^\star(u)+h(u)\big\}:
\]
if \(g\in\partial h(u^\star)\) and \(-g\in\partial P^\star(u^\star)\), adding the two subgradient inequalities gives \(P^\star(v)+h(v)\ge P^\star(u^\star)+h(u^\star)\) for every \(v\in\mathcal U\). Conversely, under the multiplier-existence condition of Proposition~\ref{prop:equilibrium} below, every solution of the resilient problem is an equilibrium, so under that condition the two notions coincide. Since minimizing over \(u\) and \(f\) jointly is the same as minimizing \(P^\star(u)+h(u)\) over \(u\), this is exactly the pointwise resilient learning problem below. This is what justifies taking the problem at the equilibrium relaxation to be PWR.

Given this equilibrium relaxation, the pointwise resilient learning problem is

\begin{prob}[R]\label{PWR}
    R^{\star} = \min_{u\in\mathcal U,\, f\in\mathcal F} \quad &
    \mathbb{E}_{(\bm{x}, y) \sim \mathcal{D}} \left[ \ell(f(\bm{x}), y) \right] + h(u) \\
    \text{s.t.} \quad &
    \ell(f(\bm{x}), y) \leq \rho + u(\bm{x}, y), \quad \text{for } \mathcal{D}\text{-almost every } (\bm{x}, y)
\end{prob}

We denote an optimal solution of \eqref{PWR} by \((f^\star,u^\star)\), which we assume exists. Note that \(R^\star\) is finite: \(\ell\ge -B\) and \(h\ge 0\) give \(R^\star\ge -B\), and \(u=(B-\rho)_+\) is feasible for every \(f\).
Equivalently, \(u^\star\) is the resilient relaxation selected by the equilibrium condition. The Lagrangian of \eqref{PWR} is \(\mathcal L(f,\lambda;u)+h(u)\).
\begin{proposition}[Resilient equilibrium and multipliers]\label{prop:equilibrium}
    Let Assumption~\ref{ass:convexity} hold, let \((f^\star,u^\star)\) solve \eqref{PWR}, and suppose \eqref{PWR} admits a multiplier \(\lambda^\star\in\Lambda_+\) with zero duality gap, i.e.,
    \[
        R^\star
        =
        \inf_{f\in\mathcal F,\, u\in\mathcal U}
        \Big\{ \mathcal L(f,\lambda^\star;u) + h(u) \Big\}.
    \]
    Then:
    \begin{enumerate}
        \item[(i)] \(\lambda^\star\) is an optimal multiplier of \eqref{PWR_u} at \(u=u^\star\), and \(P^\star(u^\star)=D^\star(u^\star)\);
        \item[(ii)] \(-\lambda^\star\in\partial P^\star(u^\star)\) and \(\lambda^\star\in\partial h(u^\star)\). In particular, \(u^\star\) is a pointwise resilient equilibrium.
    \end{enumerate}
    If, moreover, \(h\) is separable with \(\tilde h\) differentiable, then \(\lambda^\star(\bm{x},y)=\tilde h'(u^\star(\bm{x},y))\) wherever \(u^\star(\bm{x},y)>0\), and \(0\le\lambda^\star(\bm{x},y)\le\tilde h'(0)\) wherever \(u^\star(\bm{x},y)=0\). For the quadratic cost this gives \(\lambda^\star=\alpha u^\star\), i.e., \(\lambda^\star=\nabla h(u^\star)\).

    Proof is in appendix \ref{proof:equilibrium}
\end{proposition}

The next lemma shows that, under the conditions stated in it, the multiplier required in Proposition~\ref{prop:equilibrium} exists for the costs used in this paper, and gives it in closed form.

\begin{lemma}[An explicit resilient multiplier]\label{lem:explicit_multiplier}
    Let Assumption~\ref{ass:convexity} hold and let \(h\) be separable with \(\tilde h\) differentiable. Let \((f^\star,u^\star)\) solve \eqref{PWR} with \(u^\star(\bm{x},y)=\big(\ell(f^\star(\bm{x}),y)-\rho\big)_+\) (by Lemma~\ref{lem:slack_elimination} such a solution exists whenever \eqref{PWR} is solvable), and assume that either \(\tilde h'(0)=0\) or \(\mathcal D\big(\ell(f^\star(\bm{x}),y)=\rho\big)=0\). Then
    \[
        \lambda^\star(\bm{x},y)
        :=
        \tilde h'\big(u^\star(\bm{x},y)\big)\,
        \mathbbm{1}\big\{\ell(f^\star(\bm{x}),y)>\rho\big\}
    \]
    is a multiplier of \eqref{PWR} with zero duality gap, and \(0\le\lambda^\star\le\Lambda_{\max}:=\tilde h'\big((B-\rho)_+\big)\). For the quadratic cost, \(\lambda^\star=\alpha u^\star=\alpha\big(\ell(f^\star(\bm{x}),y)-\rho\big)_+\) and \(\Lambda_{\max}=\alpha(B-\rho)_+\); for the linear cost, \(\lambda^\star=\alpha\,\mathbbm{1}\{\ell(f^\star(\bm{x}),y)>\rho\}\) and \(\Lambda_{\max}=\alpha\).

    Proof is in appendix \ref{proof:explicitmultiplier}
\end{lemma}

For the linear cost, the no-ties condition is substantive. If a set of samples with positive probability has loss exactly \(\rho\) at the optimum, the multiplier on that set must be chosen in \([0,\alpha]\) so that \(f^\star\) minimizes the weighted loss, and the indicator formula above can fail there.

Thus, at equilibrium, the marginal cost of relaxing a pointwise constraint matches the dual sensitivity of that constraint. This identity explains the role of the multiplier field and motivates the primal-dual algorithm used to solve the problem.

\begin{remark}[Slack elimination]\label{rem:slack_elimination}
    Because each pointwise constraint has its own slack and \(h\) is nondecreasing, for a fixed \(f\) the cheapest feasible slack is \(u_f(\bm{x},y)=\big(\ell(f(\bm{x}),y)-\rho\big)_+\) (Lemma~\ref{lem:slack_elimination}). Hence
    \[
        R^\star
        =
        \min_{f\in\mathcal F}\;
        \mathbb E\big[\ell(f(\bm{x}),y)\big] + h(u_f),
    \]
    and for separable \(h\) the objective is \(\mathbb E\big[\ell(f(\bm{x}),y)+\tilde h\big((\ell(f(\bm{x}),y)-\rho)_+\big)\big]\). This holds without Assumption~\ref{ass:convexity}, and it is the route we use to prove Theorem~\ref{thm:primalvsdualrelationship}. For the quadratic cost, the objective adds the squared hinge \(\tfrac{\alpha}{2}(\ell-\rho)_+^2\) to the expected loss, as in the clamped-and-squared reformulation of resilient feasible learning \citep[Prop.~2]{ramirez2025feasiblelearning}, whose objective lacks the expected-loss term.
\end{remark}

%% file: 5.Parameterization.tex
\section{Solving Pointwise Resilient Learning}
Since the underlying data distribution is unknown in practice, we approximate
the population PWR problem in two steps. We first restrict the hypothesis space
to a parameterized function class, and then replace the expectations by
empirical averages over a finite sample.
\subsection{Parametric Relaxation of Pointwise Constraints}
\label{sec:formulation}

We next consider a finite-dimensional parameterization of the relaxed PWR formulation by restricting
the hypothesis space to a parametric class \( \mathcal{F}_\Theta = \{ f_\theta : \theta \in \Theta\} \).
In the functional setting of the previous section, convexity (Assumption~\ref{ass:convexity}) underlies
the duality and sensitivity results. Parameterizations such as neural networks introduce non-convexity, and therefore
these guarantees may no longer hold in general.

Nevertheless, it is possible to formulate a parameterized Lagrangian that mirrors the original formulation:
\begin{equation*}
    \label{eq:param_lagrangian}
    \mathcal{L}(\theta,u,\lambda)
    =
    \mathbb{E}_{(\bm{x},y)\sim\mathcal{D}}
    \!\left[
        \ell(f_\theta(\bm{x}),y)
        +
        \lambda(\bm{x},y)\bigl(\ell(f_\theta(\bm{x}),y)-\rho-u(\bm{x},y)\bigr)
    \right]
    +
    h(u).
\end{equation*}

Because \( \mathcal{F}_\Theta \) may be highly non-convex, strong duality is not guaranteed. For finitely
many constraints in expectation, prior work~\citep{NEURIPS2023_e32349fe,Chamon_2023} bounds the gap between
the parameterized empirical dual problem and the functional problem, and analyzes dual ascent methods built on
approximate minimizers of the Lagrangian. These results do not apply directly to pointwise constraints, whose
number grows with the sample. For PWR, we instead derive the approximation bound of
Theorem~\ref{thm:primalvsdualrelationship} directly from the slack elimination of Remark~\ref{rem:slack_elimination}.
This bound does not require convexity. It concerns optimal values, and we do not claim that
Algorithm~\ref{alg:pwr} converges to a global saddle point.

A second source of approximation error comes from the expressiveness of \( \mathcal{F}_\Theta \). We
assume that the parameterization is sufficiently rich to approximate functions in \( \mathcal{F} \):
\begin{assumption}[Approximation]
    \label{ass:approx}
    \( \mathcal{F}_\Theta\subseteq\mathcal{F} \), and for every \( f\in\mathcal{F} \) there exists \( \theta\in\Theta \) such that
    \begin{equation*}
        \label{eq:approximation_error}
        \sup_{\bm{x}}
        \bigl|
            f(\bm{x}) - f_\theta(\bm{x})
        \bigr|
        \;\le\;
        \epsilon .
    \end{equation*}
\end{assumption}
This assumption is standard in function-approximation theory and allows
us to relate the optimal parameterized solution to the functional optimum. A uniform (rather than
in-expectation, as in \citealt{NEURIPS2023_e32349fe}) approximation is needed here because the constraints are pointwise.

\subsection{Empirical Approximation}
\label{sec:empirical_approximation}

The parameterized PWR formulation in Section~\ref{sec:formulation} still depends on population expectations over the unknown
distribution \( \mathcal{D} \). In practice, we replace these expectations by empirical averages over a
sample \( \{(\bm{x}_i,y_i)\}_{i=1}^N \), leading to the empirical Lagrangian
\begin{equation*}
    \label{eq:empirical_lagrangian}
    \hat{\mathcal{L}}(\theta,\bm{u},\bm{\lambda})
    =
    \frac{1}{N}
    \sum_{i=1}^N
    \left[
        \ell(f_\theta(\bm{x}_i),y_i)
        +
        \lambda_i\bigl(\ell(f_\theta(\bm{x}_i),y_i)-\rho-u_i\bigr)
    \right]
    +
    \hat{h}(\bm{u}),
    \qquad
    \hat{h}(\bm{u})
    =
    \frac{1}{N}\sum_{i=1}^N \tilde h(u_i),
\end{equation*}
where \( \bm{u},\bm{\lambda}\in\mathbb{R}^N_+ \) collect the values \( u_i = u(\bm{x}_i,y_i) \) and \( \lambda_i = \lambda(\bm{x}_i,y_i) \) on the sample (the sample-wise multipliers), and \( h \) is separable. For the quadratic and linear costs, \( \hat{h}(\bm{u})=\tfrac{\alpha}{2N}\|\bm{u}\|_2^2 \) and \( \hat{h}(\bm{u})=\tfrac{\alpha}{N}\|\bm{u}\|_1 \), respectively.


The empirical primal and dual problems are
\[
    \hat{P}^*_\theta
    =
    \min_{\theta,\;\bm{u}\ge 0}
    \max_{\bm{\lambda} \in \mathbb{R}^N_+}
    \hat{\mathcal{L}}(\theta,\bm{u},\bm{\lambda}),
    \qquad
    \hat{D}^*_\theta
    =
    \max_{\bm{\lambda} \in \mathbb{R}^N_+}
    \min_{\theta,\;\bm{u}\ge 0}
    \hat{\mathcal{L}}(\theta,\bm{u},\bm{\lambda}).
\]
The connection between empirical and population objectives is provided by classical uniform convergence
results \citep{vapnik2000nature,BartlettMendelson2002}. Let \( \psi(t):=\tilde h\big((t-\rho)_+\big) \), and let
\( \Lambda_{\max} \) be the Lipschitz constant of \( \tilde h \) on \( [0,(B-\rho)_+] \), i.e.,
\( \Lambda_{\max}=\tilde h'\big((B-\rho)_+\big) \) as in Lemma~\ref{lem:explicit_multiplier}; then \( \psi \)
is \( \Lambda_{\max} \)-Lipschitz on \( [-B,B] \). We adopt the following empirical bound assumption.
\begin{assumption}[Uniform convergence]
    \label{ass:ugc}
    With probability at least \( 1-\delta \), uniformly over \( f_\theta\in\mathcal{F}_\Theta \),
    \begin{equation*}
        \left|
            \mathbb{E}[\ell(f_\theta(\bm{x}),y)]
            -
            \frac{1}{N}
            \sum_{i=1}^N \ell(f_\theta(\bm{x}_i),y_i)
        \right|
        \le
        \zeta(N,\delta),
    \end{equation*}
    and

    \begin{equation*}
        \left|
            \mathbb{E}\big[\psi\big(\ell(f_\theta(\bm{x}),y)\big)\big]
            -
            \frac{1}{N}\sum_{i=1}^N \psi\big(\ell(f_\theta(\bm{x}_i),y_i)\big)
        \right|
        \le
        \Lambda_{\max}\,\zeta_2(N,\delta).
    \end{equation*}
\end{assumption}

This condition ensures that the empirical objective provides a reliable approximation of the
population objective. When \( \Lambda_{\max}>0 \), \( \psi/\Lambda_{\max} \) is \(1\)-Lipschitz, vanishes at \(0\),
and takes values in \( [0,2B] \), so the second condition follows from the same Rademacher-complexity argument
as the first by the contraction property \citep[Thm.~12]{BartlettMendelson2002}, and \( \zeta_2 \) is of the same
order as \( \zeta \). Consequently, the optimal value of the empirical problem approximates that of the
population PWR formulation, with accuracy controlled by \( \zeta(N,\delta) \) and \( \zeta_2(N,\delta) \).

\begin{theorem}
        Let Assumptions~\ref{ass:approx}, \ref{ass:ugc} and~\ref{ass_lipschitz_cont} hold, let \( h \) be separable,
        and let \( (f^\star,u^\star) \) solve \eqref{PWR}. Then, with probability at least \( 1-\delta \),
        \begin{equation*}
            \big|\hat{P}_\theta^\star - R^\star\big|
            \le h ( u^\star + K\epsilon \mathbbm{1} ) - h( u^\star )
            + K\epsilon + \zeta(N, \delta) + \Lambda_{\max} \cdot \zeta_2(N, \delta),
        \end{equation*}
        By weak duality, \( \hat{D}_\theta^\star\le\hat{P}_\theta^\star \), so the empirical dual value also satisfies the following one-sided upper bound:
        \begin{equation*}
            \hat{D}_\theta^\star - R^\star
            \le h ( u^\star + K\epsilon \mathbbm{1} ) - h( u^\star )
            + K\epsilon + \zeta(N, \delta) + \Lambda_{\max} \cdot \zeta_2(N, \delta)
        \end{equation*}
        where \( \mathbbm{1} \) is the constant function equal to one, and \( \Lambda_{\max} \) upper bounds the optimal multipliers \( \lambda^\star \) of Lemma~\ref{lem:explicit_multiplier}.
        Proof is in appendix \ref{proof:problemgap}
        \label{thm:primalvsdualrelationship}
    \end{theorem}
    
The bound on \( \hat{D}_\theta^\star \) is one-sided: when the parameterized problem has a duality gap, the empirical dual value may underestimate \( R^\star \).

%% file: 9.Appendix_algo.tex
\subsection{Optimization via Alternating Gradient Descent-Ascent (AGDA)}

To optimize the Lagrangian, we use Alternating Gradient Descent-Ascent (AGDA), a variant of gradient descent-ascent (GDA) in which the primal and dual variables are updated in an alternating rather than simultaneous manner. Prior work \citep{zhang2022nearoptimallocalconvergencealternating} shows that alternating updates enjoy better local convergence than simultaneous ones in smooth min-max problems.

Algorithm~\ref{alg:pwr} alternates between a projected gradient ascent step on the per-sample multipliers \( \lambda_i \) and a gradient descent step on the model parameters \( \theta \). Since the slack \( u \) can be eliminated in closed form, both steps operate on the reduced Lagrangian (Appendix~\ref{proof:reducedlagrangian}). The resulting dual update is defined below.

\begin{algorithm}[t]
\caption{PWR: Pointwise Resilient Constrained Learning (alternating primal--dual)}
\label{alg:pwr}
\begin{algorithmic}[1]
\REQUIRE Training set $\{(x_i, y_i)\}_{i=1}^{N}$; step sizes $\eta_\theta, \eta_\lambda$; constraint level $\rho$; penalty $\alpha > 0$; batch size $b$; iterations $T$
\STATE Initialize model parameters $\theta_0$ and multipliers $\lambda_i \leftarrow 0$ for $i = 1, \dots, N$
\FOR{$t = 0, 1, \dots, T-1$}
    \STATE Sample a minibatch $\mathcal{I}_t \subset \{1, \dots, N\}$ with $|\mathcal{I}_t| = b$
    \STATE Compute per-sample losses $g_i(\theta_t) = \ell\big(f_{\theta_t}(x_i), y_i\big)$ for $i \in \mathcal{I}_t$
    \FOR{$i \in \mathcal{I}_t$}
        \STATE $\lambda_i \leftarrow \textsc{DualUpdate}\big(\lambda_i,\; g_i(\theta_t)\big)$ 
    \ENDFOR
    \STATE $\theta_{t+1} \leftarrow \theta_t - \eta_\theta \, \nabla_\theta \dfrac{1}{b} \displaystyle\sum_{i \in \mathcal{I}_t} \big(1 + \lambda_i\big)\, g_i(\theta_t)$
\ENDFOR
\ENSURE $\theta_T$, $\lambda$
\end{algorithmic}
\end{algorithm}

\begin{equation*}
\label{eq:dual-update}
\textsc{DualUpdate}(\lambda_i, g_i) =
\begin{cases}
\big[\lambda_i + \eta_\lambda \big(g_i - \rho - \lambda_i / \alpha\big)\big]_{+}
  & \text{$\ell_2$ slack penalty, } \hat{h}(\bm{u}) = \tfrac{\alpha}{2N}\|\bm{u}\|_2^2, \\[4pt]
\min\!\big\{\alpha,\; \big[\lambda_i + \eta_\lambda \big(g_i - \rho\big)\big]_{+}\big\}
  & \text{$\ell_1$ slack penalty, } \hat{h}(\bm{u}) = \tfrac{\alpha}{N}\|\bm{u}\|_1.
\end{cases}
\end{equation*}
where $[\,\cdot\,]_+ = \max\{0, \cdot\}$.

%% file: 6.Experiments.tex
\label{sec:experiments}

In contrast to empirical risk minimization (ERM), which optimizes average
loss, Pointwise Resilient Learning (PWR) introduces requirements on individual
losses together with adaptive relaxations. We evaluate this behavior from two perspectives. We first examine how
resilience changes the distribution of losses, with particular attention to
the trade-off between average performance and the upper tail. We then ask
whether these changes have meaningful consequences for the underlying tasks.

We consider three settings with different data types and learning objectives:
age regression on UTKFace, demand regression on Bike Sharing, and Direct
Preference Optimization (DPO) on ORCA preference pairs. The first two are
regression problems, while ORCA evaluates the same framework in preference
optimization for a language model. Full details on preprocessing, model
architectures, optimization, and hyperparameters are provided in
Appendix~\ref{appendix:exp-details}.


\subsection{Mean--Tail Performance}
\label{sec:mean_tail}

We begin by examining how resilience changes average and extreme losses.
Table~\ref{tab:main_results} reports representative operating points for ERM
and PWR. The main pattern is a redistribution of loss rather than uniform
improvement across all statistics. As the resilience parameter is varied, PWR
moves away from solutions strongly focusing on average-risk minimization
toward solutions with stronger control of large individual losses.

\begin{table*}[t]
    \centering
    \small
    \setlength{\tabcolsep}{5pt}
    \caption{
    Mean and maximum losses for ERM and PWR on ORCA ($\rho $= 0.3)}
    \label{tab:main_results}


    \resizebox{\textwidth}{!}{%
    \begin{tabular}{llcccccc}
        \toprule
        Dataset & Method & $\alpha$ 
        & Train Avg. & Train Max & Val Avg. & Val Max \\
        \midrule
        \midrule
        {ORCA}
        & ERM & -- & 
        $0.2674 \pm 0.0029$ &
        $3.4441 \pm 0.2496$ &
        $0.4073 \pm 0.0024$ &
        $7.6830 \pm 0.0910$ \\

        & PWR & $0.1$  &
        $0.2706 \pm 0.0005$ &
        $2.9387 \pm 0.2212$ &
        $0.4068 \pm 0.0017$ &
        $7.6128 \pm 0.2664$ \\

        & PWR & $0.2$  &
        $0.2684 \pm 0.0004$ &
        $2.7466 \pm 0.1365$ &
        $0.4062 \pm 0.0007$ &
        $7.4313 \pm 0.1929$ \\

        & PWR & $0.5$  &
        $0.2673 \pm 0.0029$ &
        $2.7094 \pm 0.1410$ &
        $0.4085 \pm 0.0014$ &
        $7.1172 \pm 0.0924$ \\

        & PWR & $0.7$  &
        $0.2694 \pm 0.0002$ &
        $2.4866 \pm 0.1659$ &
        $0.4072 \pm 0.0004$ &
        $7.2087 \pm 0.2195$ \\

        & PWR & $0.9$  &
        $0.2699 \pm 0.0015$ &
        $2.6082 \pm 0.1386$ &
        $0.4084 \pm 0.0017$ &
        $6.9356 \pm 0.1076$ \\

        & PWR & $1$ &
        $0.2699 \pm 0.0013$ &
        $2.5072 \pm 0.0930$ &
        $0.4099 \pm 0.0011$ &
        $7.1048 \pm 0.1566$ \\

        \bottomrule
    \end{tabular}
    }
\end{table*}

Although maximum loss provides a direct measure of the most extreme error, it
is determined by a single observation and can therefore be sensitive to an
isolated noisy or atypical sample. We consequently use
$\operatorname{CVaR}_{99}$ to characterize the upper tail more robustly.
Unlike the maximum, $\operatorname{CVaR}_{99}$ averages the losses of the
worst-performing $1\%$ of samples and therefore captures whether the effect
extends beyond one extreme point.


\begin{figure*}[t]
    \centering

    \begin{minipage}[t]{0.49\textwidth}
        \centering
        \includegraphics[width=\linewidth]
        {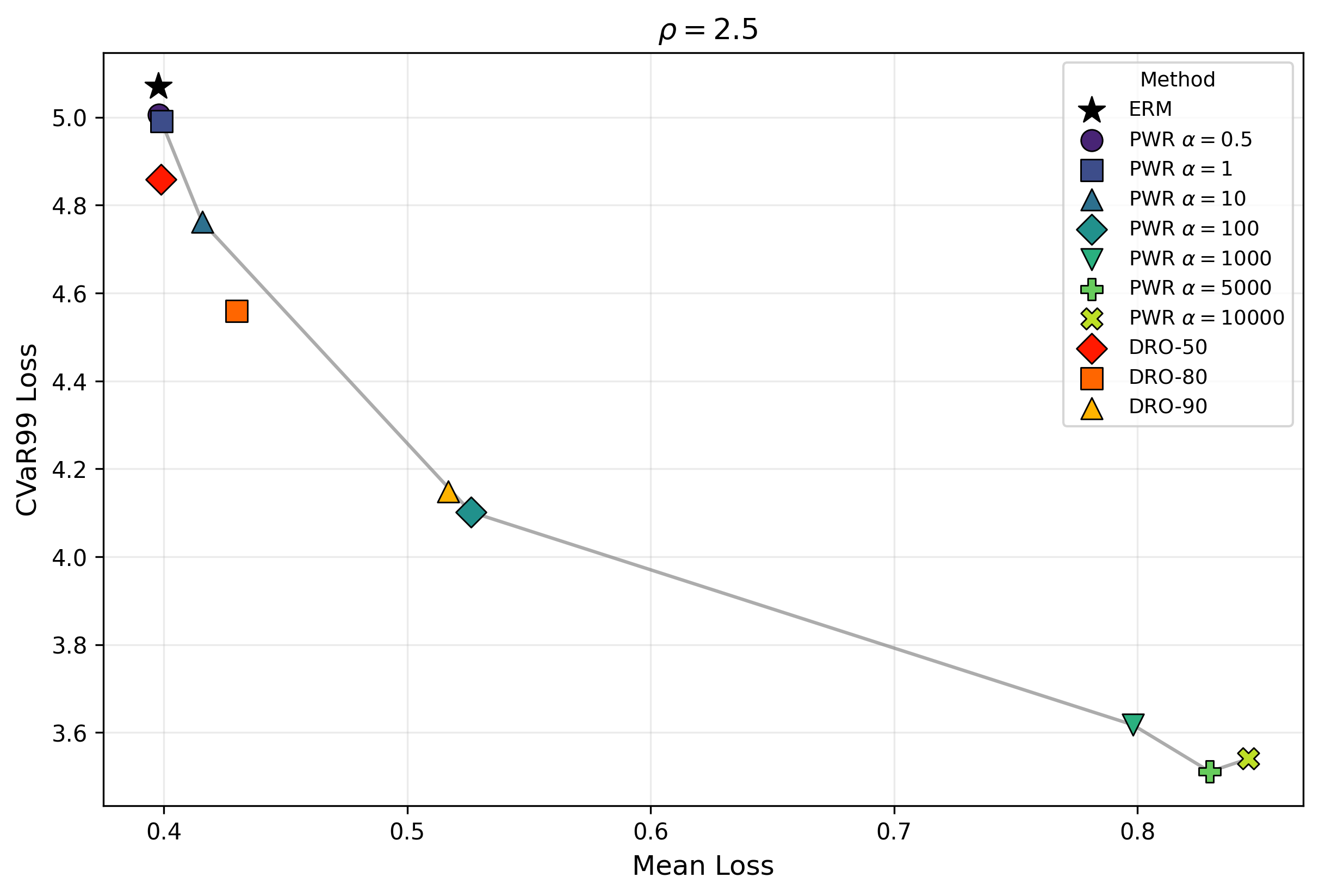}

        \small (a) UTKFace ($\rho=2.5$)
    \end{minipage}
    \hfill
    \begin{minipage}[t]{0.49\textwidth}
        \centering
        \includegraphics[width=\linewidth]
        {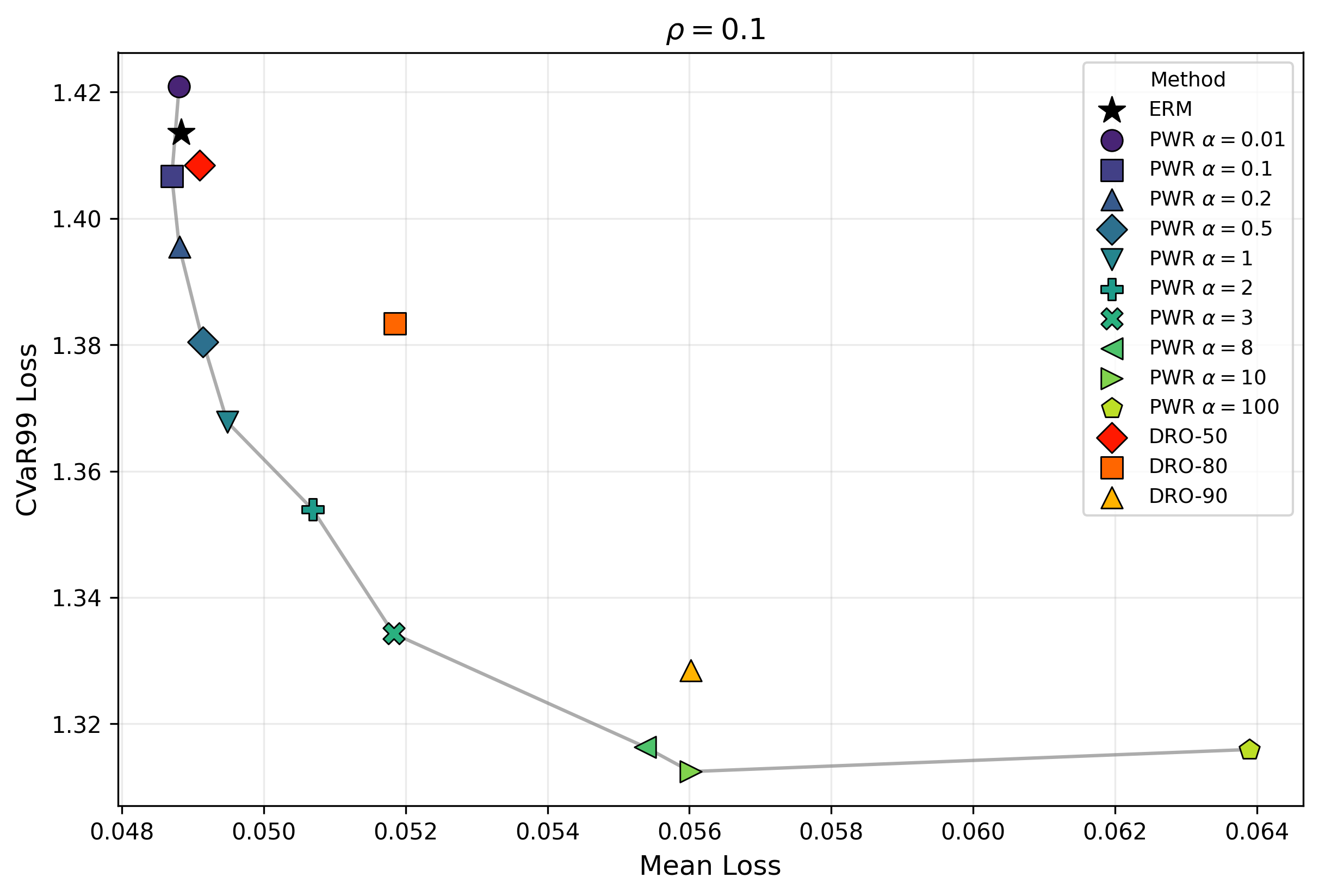}

        \small (b) Bike ($\rho=0.1$)
    \end{minipage}

    \caption{
    Val mean loss vs $\operatorname{CVaR}_{99}$ for ERM,
DRO, and PWR on UTKFace ($\rho=2.5$) and Bike Sharing
($\rho=0.1$).
    }
    \label{fig:mean_cvar_m}
\end{figure*}

Figure~\ref{fig:mean_cvar_m} makes this trade-off explicit. On UTKFace, PWR
solutions initially remain close to ERM in mean loss while reducing
$\operatorname{CVaR}_{99}$. Stronger settings move farther from the ERM mean
and obtain larger reductions in upper-tail loss. The relationship is not
strictly monotone for every adjacent value of $\alpha$, but the overall shift
is clear: stronger pointwise control permits lower tail loss in exchange for
a greater departure from the minimum-mean solution.
At $\rho=2.5$ and $\alpha=100$, PWR obtains a slightly lower
validation $\operatorname{CVaR}_{99}$ than DRO-90 ($4.1020$
versus $4.1487$), with a slightly higher mean loss ($0.5261$
versus $0.5169$). Increasing $\alpha$ to $1000$ further reduces
$\operatorname{CVaR}_{99}$ to $3.6178$, while increasing the
mean loss to $0.7980$. These results illustrate the trade-off
between average performance and upper-tail loss.

The same pattern is also visible on Bike Sharing. The ERM solution
occupies the low-mean, high-tail region of the plot, while increasing
resilience moves the PWR solutions toward lower
$\operatorname{CVaR}_{99}$. Stronger settings obtain lower
upper-tail loss while increasing the validation mean. This
indicates that the mean--tail trade-off also appears in demand
regression.


\begin{figure*}[t]
    \centering

    \begin{minipage}[t]{0.49\textwidth}
        \centering
        \includegraphics[width=\linewidth]
        {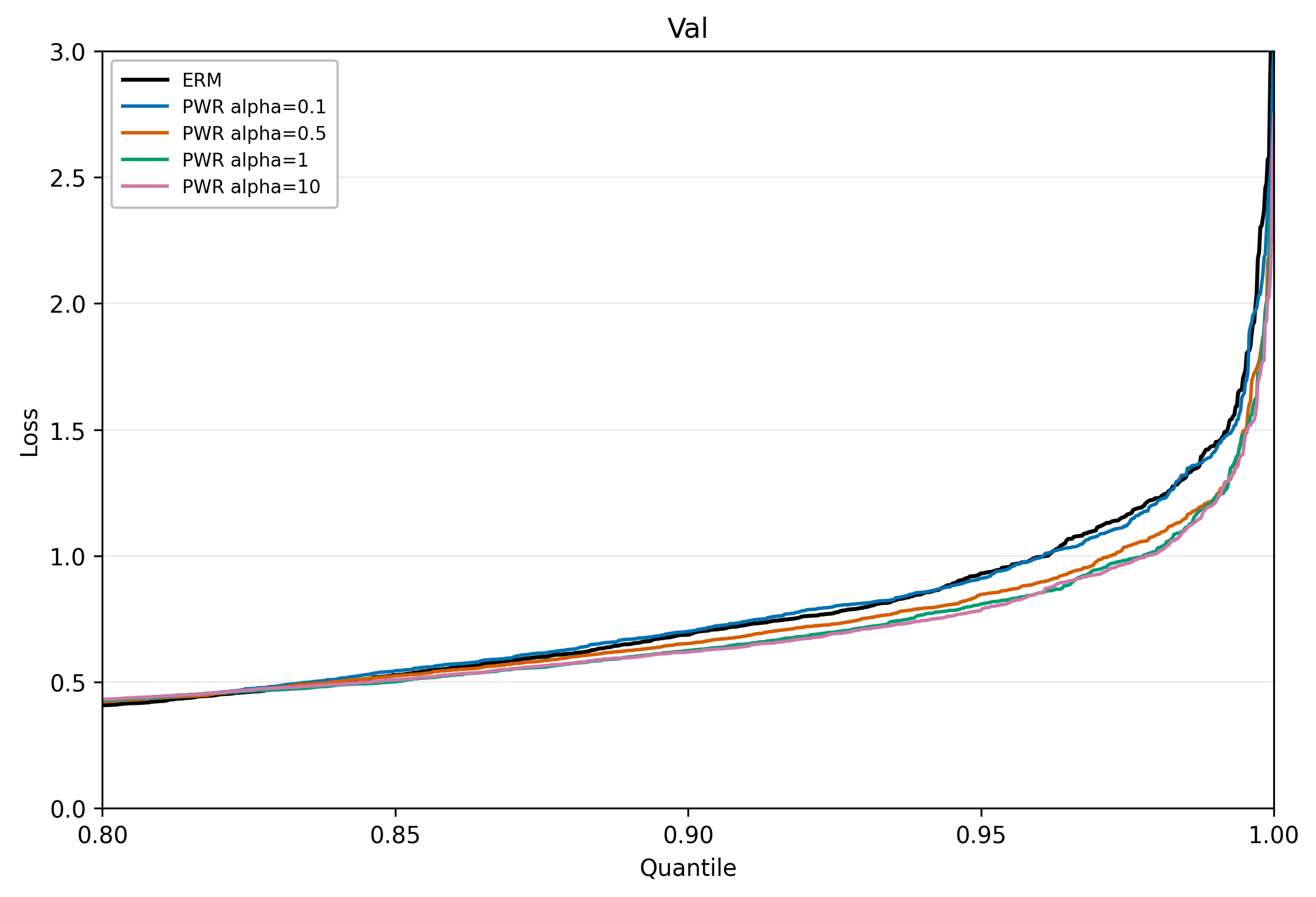}
    \end{minipage}
    \hfill
    \begin{minipage}[t]{0.49\textwidth}
        \centering
        \includegraphics[width=\linewidth]
        {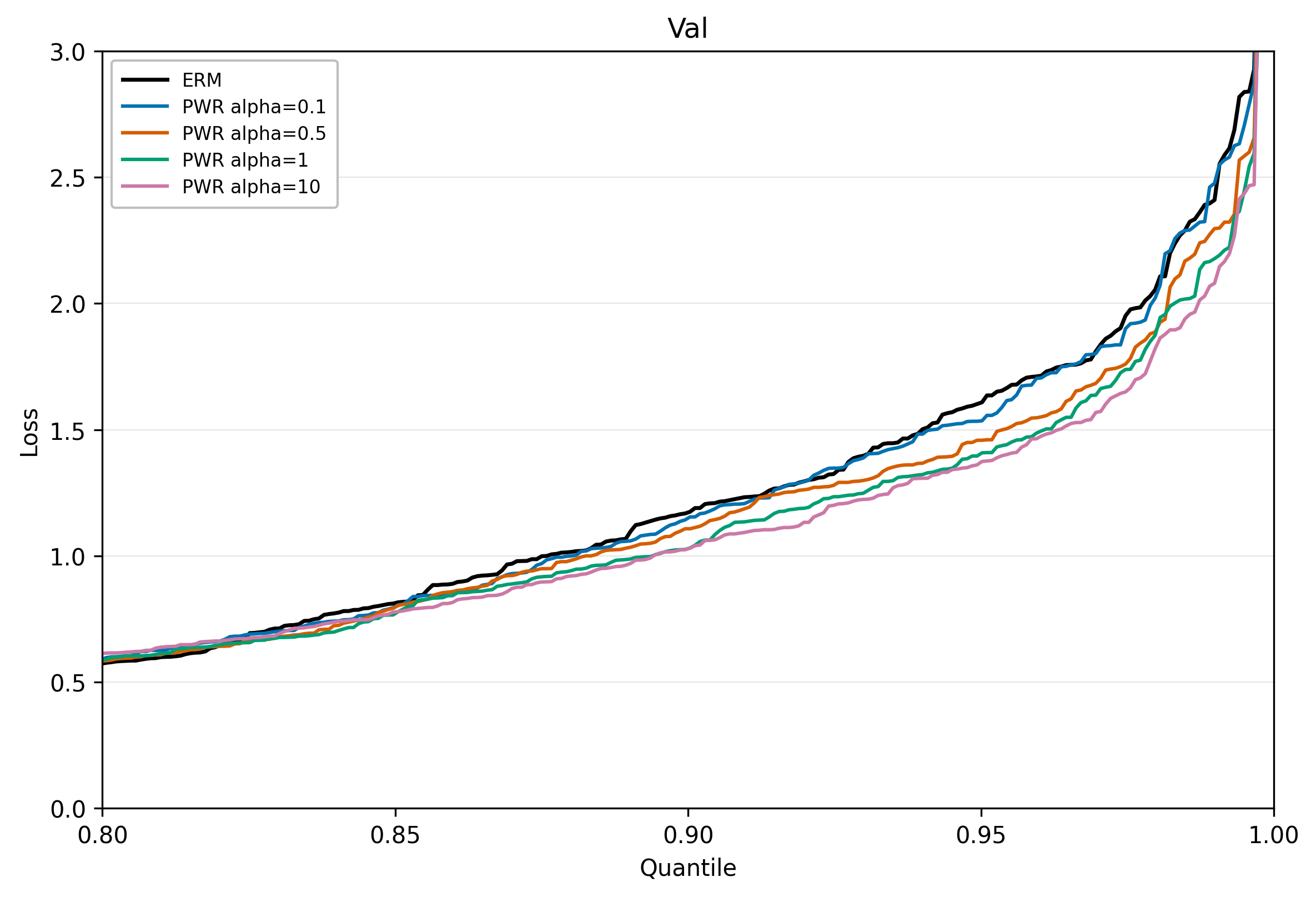}
    \end{minipage}

    \caption{
    Quantile on ORCA for ERM and PWR at different
    resilience levels.
    }
    \label{fig:orca_cdf}
\end{figure*}
The ORCA loss distributions provide a complementary view of the same effect.
As shown in Figure~\ref{fig:orca_cdf}, the PWR curves differ most visibly from
ERM in the upper tail of the distribution, above roughly the 90th percentile. The separation in this region
is consistent with the reduction in $\operatorname{CVaR}_{99}$ observed in
Figure~\ref{fig:mean_cvar_m}: resilience changes the behavior of the high-loss
examples without requiring a corresponding uniform shift of the entire loss
distribution.


\subsection{Implications for Downstream Performance}
\label{sec:downstream}

The previous results show that PWR changes how loss is distributed across
samples. We next examine what this redistribution means in the units or
performance measures that are natural for each task.


\paragraph{UTKFace: reducing large age-prediction errors.}

\begin{figure*}[t]
    \centering

    \begin{minipage}[t]{0.19\textwidth}
        \centering
        \includegraphics[width=0.72\linewidth]{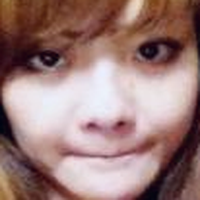}

        \vspace{1mm}

        \includegraphics[width=\linewidth]{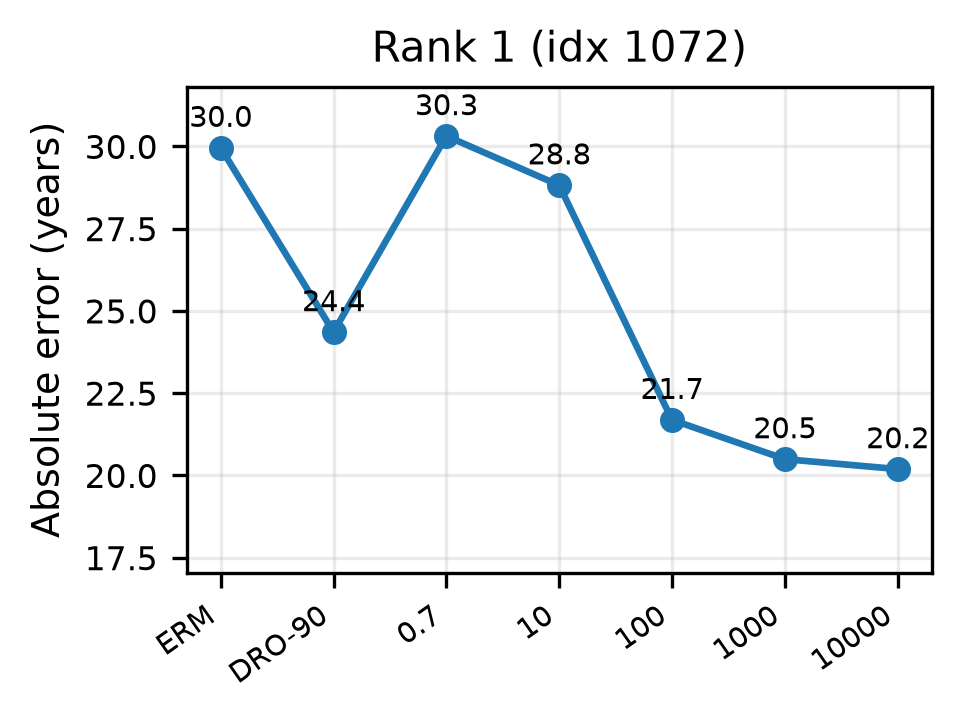}

        \small (a) Rank 1
    \end{minipage}
    \hfill
    \begin{minipage}[t]{0.19\textwidth}
        \centering
        \includegraphics[width=0.72\linewidth]{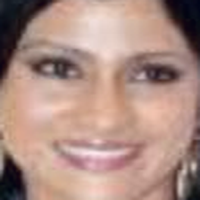}

        \vspace{1mm}

        \includegraphics[width=\linewidth]{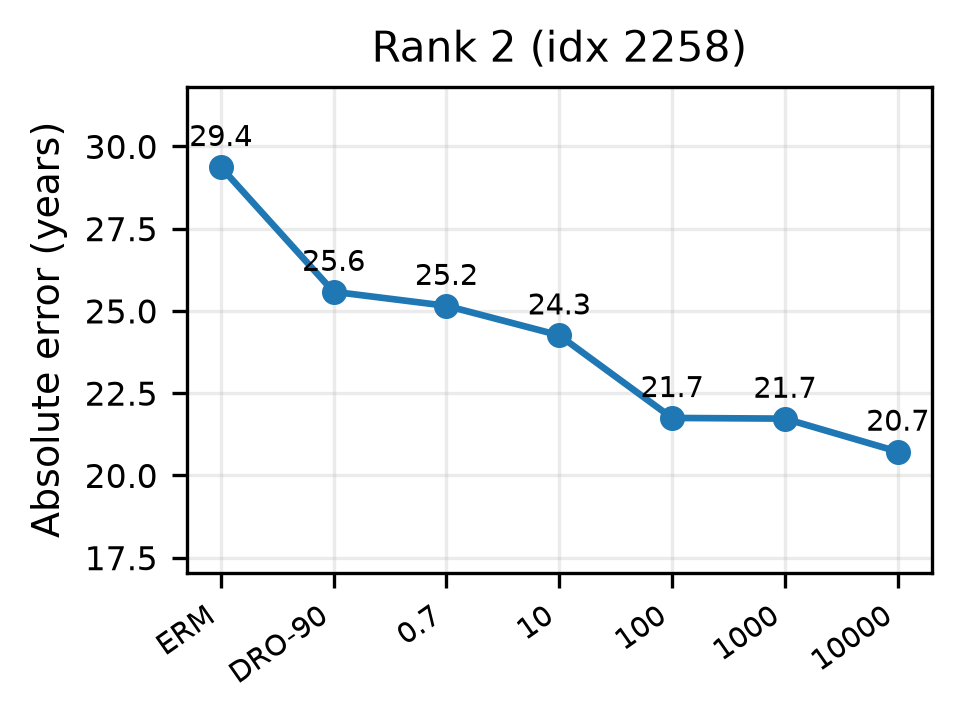}

        \small (b) Rank 2
    \end{minipage}
    \hfill
    \begin{minipage}[t]{0.19\textwidth}
        \centering
        \includegraphics[width=0.72\linewidth]{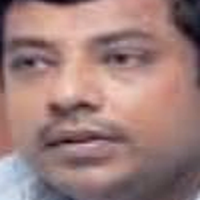}

        \vspace{1mm}

        \includegraphics[width=\linewidth]{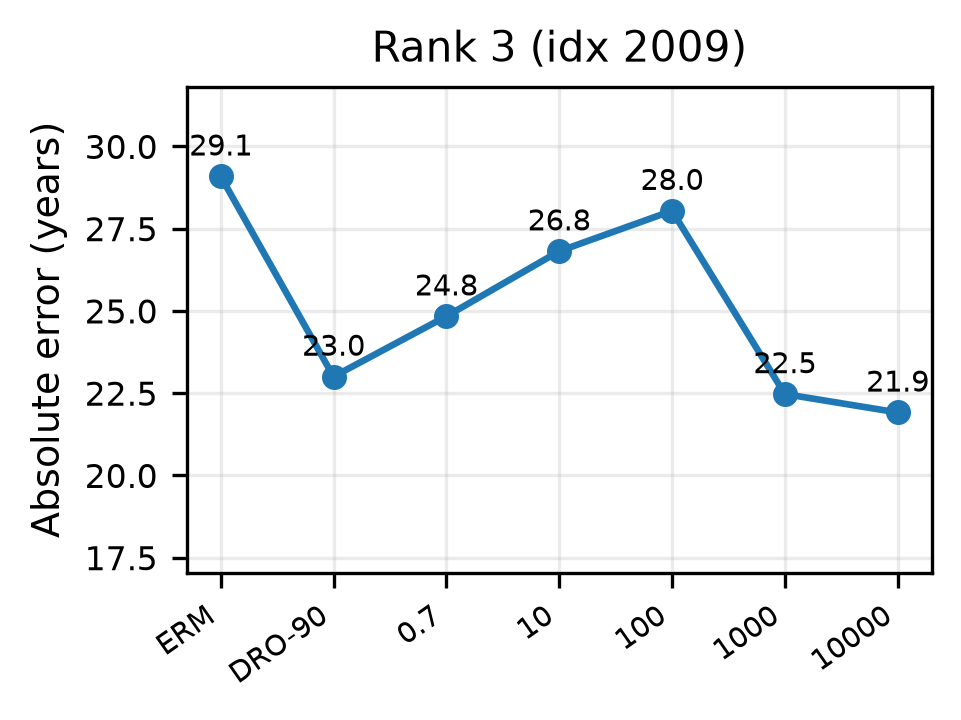}

        \small (c) Rank 3
    \end{minipage}
    \hfill
    \begin{minipage}[t]{0.19\textwidth}
        \centering
        \includegraphics[width=0.72\linewidth]{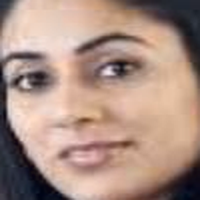}

        \vspace{1mm}

        \includegraphics[width=\linewidth]{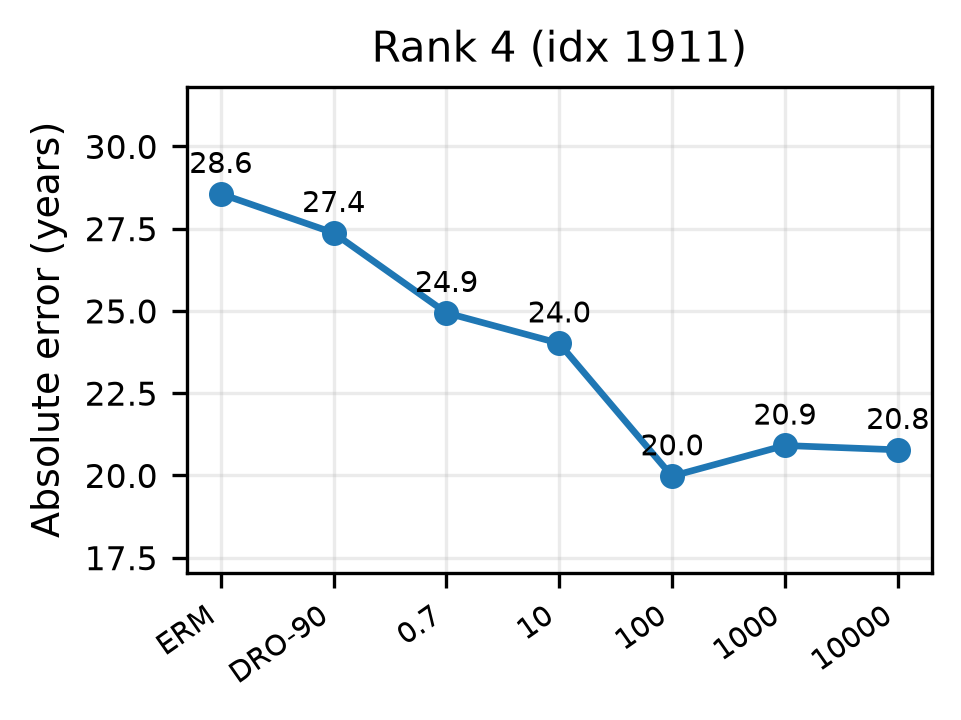}

        \small (d) Rank 4
    \end{minipage}
    \hfill
    \begin{minipage}[t]{0.19\textwidth}
        \centering
        \includegraphics[width=0.72\linewidth]{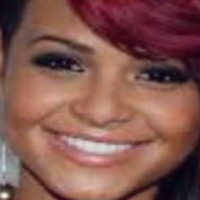}

        \vspace{1mm}

        \includegraphics[width=\linewidth]{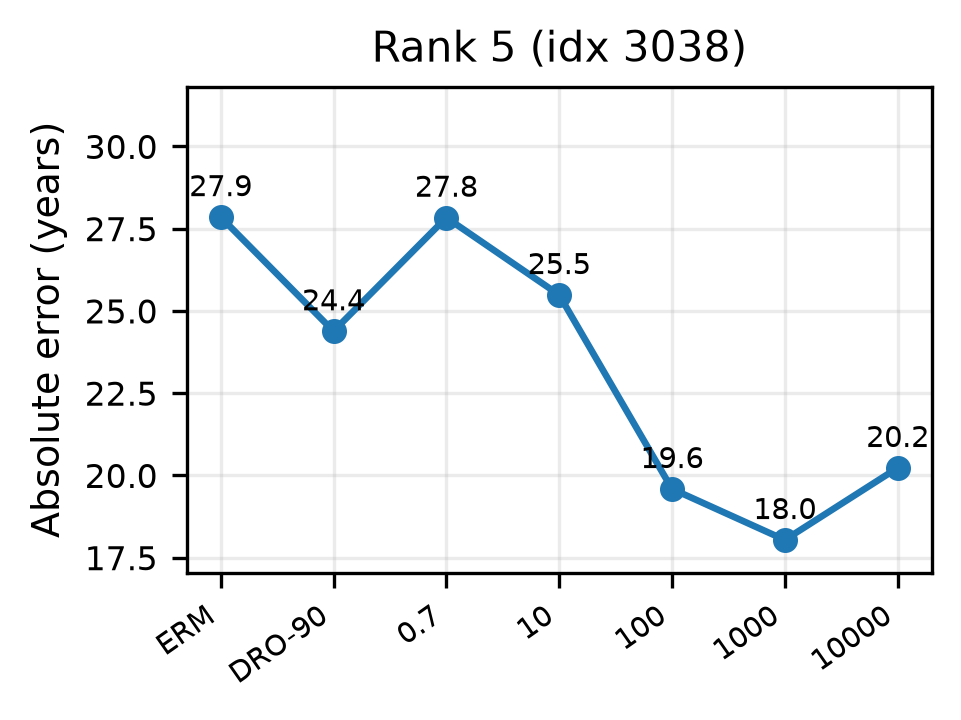}

        \small (e) Rank 5
    \end{minipage}
    \caption{
    Absolute age-prediction error, in years, for the five UTKFace
validation samples with the largest loss under ERM. The same
samples are evaluated under DRO-90 and PWR with $\rho=2.5$
for increasing values of $\alpha$.
    }
    \label{fig:utk_top5_years_v}
\end{figure*}

For UTKFace, normalized squared losses are difficult to interpret
directly. We therefore convert the errors of the five worst ERM
validation examples back to years and evaluate the same fixed
samples under DRO-90 and PWR.
Figure~\ref{fig:utk_top5_years_v} shows the resulting absolute
age errors.

The improvement in tail loss corresponds to substantial reductions
in actual age-prediction error. For the highest-loss ERM example,
the error decreases from approximately $30.0$ years under ERM
to $21.7$ years at $\alpha=100$ and $20.2$ years at
$\alpha=10000$. The other four examples show the same broad
behavior. At $\alpha=10000$, all five examples have errors below
$22$ years, compared with ERM errors of $30.0$, $29.4$, $29.1$,
$28.6$, and $27.9$ years, respectively.

The trajectories are not monotone for every sample. For example,
some errors initially increase before decreasing at larger values
of $\alpha$. Nevertheless, all five examples admit PWR settings
with substantially smaller errors than ERM and DRO. The reduction in the
statistical upper tail therefore corresponds to a meaningful
reduction in prediction error on the examples most poorly
served by ERM.


\paragraph{ORCA: improved preference accuracy.}

For ORCA, changes in the loss distribution are also reflected in
preference accuracy. Table~\ref{tab:orca_preference_accuracy}
compares ERM, DRO-90, and two selected PWR configurations.
PWR achieves higher mean validation preference accuracy than ERM
despite comparable or slightly larger mean validation DPO loss.
In particular, $\alpha = 0.7$ increases validation accuracy
from $82.55\%$ to $83.25\%$, a gain of $0.70$ percentage points.
DRO-90 obtains a lower validation accuracy of $79.34\%$.

\begin{table}[htbp]
    \centering
    \caption{
        ORCA validation preference accuracy (\%) with $\rho = 0.3$}
    \label{tab:orca_preference_accuracy}
    \begin{tabular}{@{}lcc@{}}
        \toprule
        Method & $\alpha$ & Validation accuracy (\%) \\
        \midrule
        ERM & -- & $82.55 \pm 0.13$ \\
        DRO-90 & -- & $79.34 \pm 0.93$ \\
        \midrule
        PWR & $0.5$ & $83.00 \pm 0.43$ \\
        PWR & $0.7$ & $\mathbf{83.25 \pm 0.20}$ \\
        \bottomrule
    \end{tabular}
\end{table}

These results show that a higher mean validation DPO loss need
not imply lower preference accuracy. For the selected PWR
configurations, the reductions in upper-tail loss are accompanied
by an increase in the fraction of validation pairs ranked correctly.
Conversely, DRO-90's stronger tail-loss performance does not
translate into higher validation preference accuracy.

\paragraph{Bike Sharing: tail improvements across time periods.}

For Bike Sharing, aggregate validation statistics obscure an important
temporal structure: errors during periods of high demand are more consequential
than errors during low-demand hours. We therefore evaluate
$\operatorname{CVaR}_{95}$ separately during the morning peak
(07--09), evening peak (16--19), and off-peak periods, and repeat the
comparison using only working days.

\begin{figure}[t]
    \centering
    \includegraphics[width=\linewidth]
    {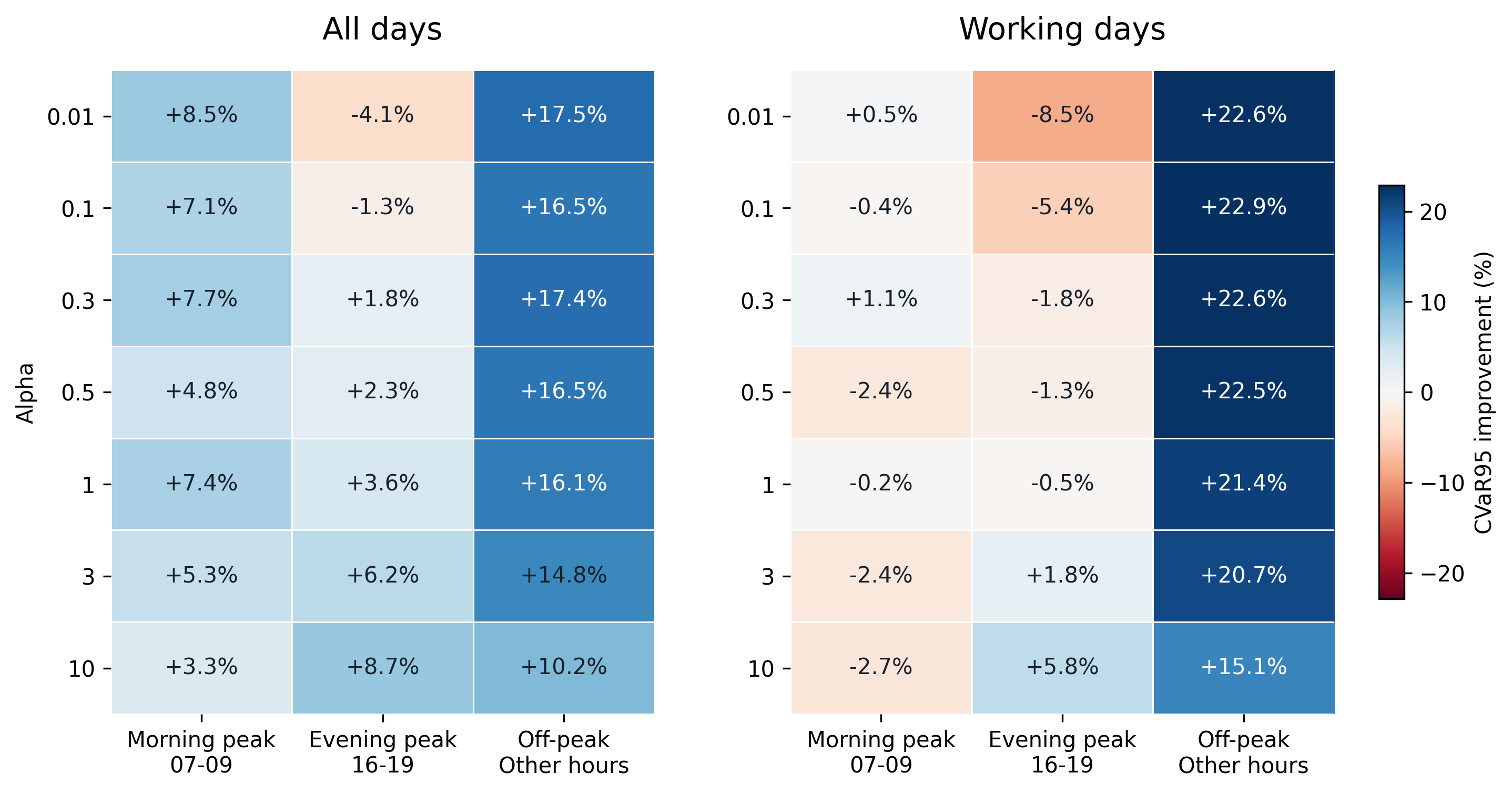}
    \caption{
    Percentage change in Bike Sharing validation
    $\operatorname{CVaR}_{95}$ for PWR relative to ERM across time periods.
    }
    \label{fig:bike_peak}
\end{figure}

Figure~\ref{fig:bike_peak} shows that the strongest improvement
is concentrated in off-peak periods. Across all days, the
off-peak improvement ranges from approximately $10.2\%$ to
$17.5\%$. Restricting the comparison to working days strengthens
this effect, with improvements ranging from $15.1\%$ to
$22.9\%$. In contrast, the morning and evening peak periods
show smaller and less consistent changes, although evening-peak
improvements increase at larger values of $\alpha$.

This distinction is not visible from the overall validation mean
alone. The Bike Sharing results indicate that resilience can
redistribute prediction error toward better tail behavior
specifically during off-peak periods. At the same time, the
negative changes observed in some peak-period cells reinforce
the trade-off interpretation: the gain is not uniform over all
subsets of the data, but depends on where the additional
pointwise emphasis is most useful.

\paragraph{Effect of the pointwise tolerance on mean loss.}

\begin{figure*}[t]
    \centering

    \begin{minipage}[t]{0.49\textwidth}
        \centering
        \includegraphics[width=\linewidth]
        {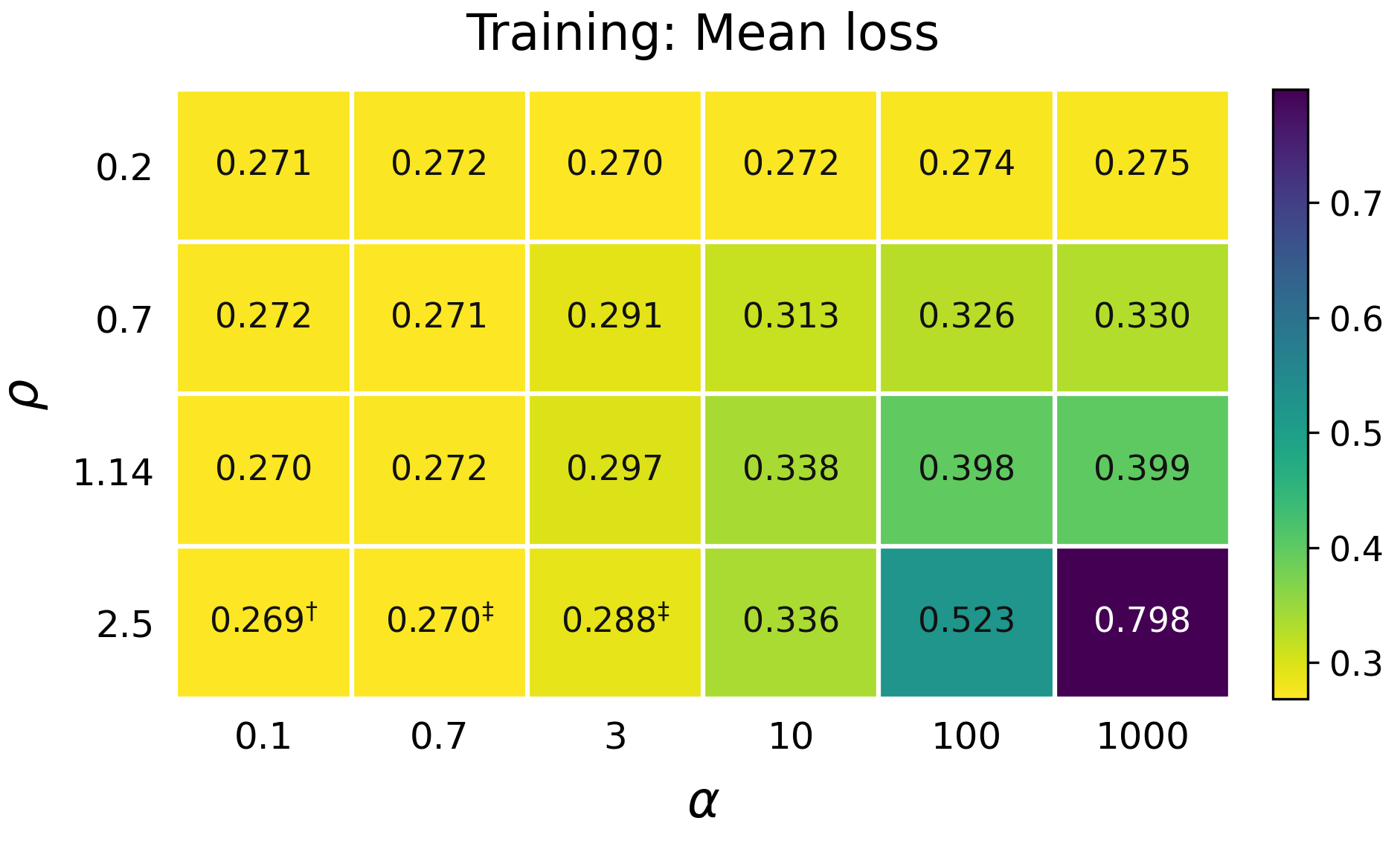}

        \small (a) Train
    \end{minipage}
    \hfill
    \begin{minipage}[t]{0.49\textwidth}
        \centering
        \includegraphics[width=\linewidth]
        {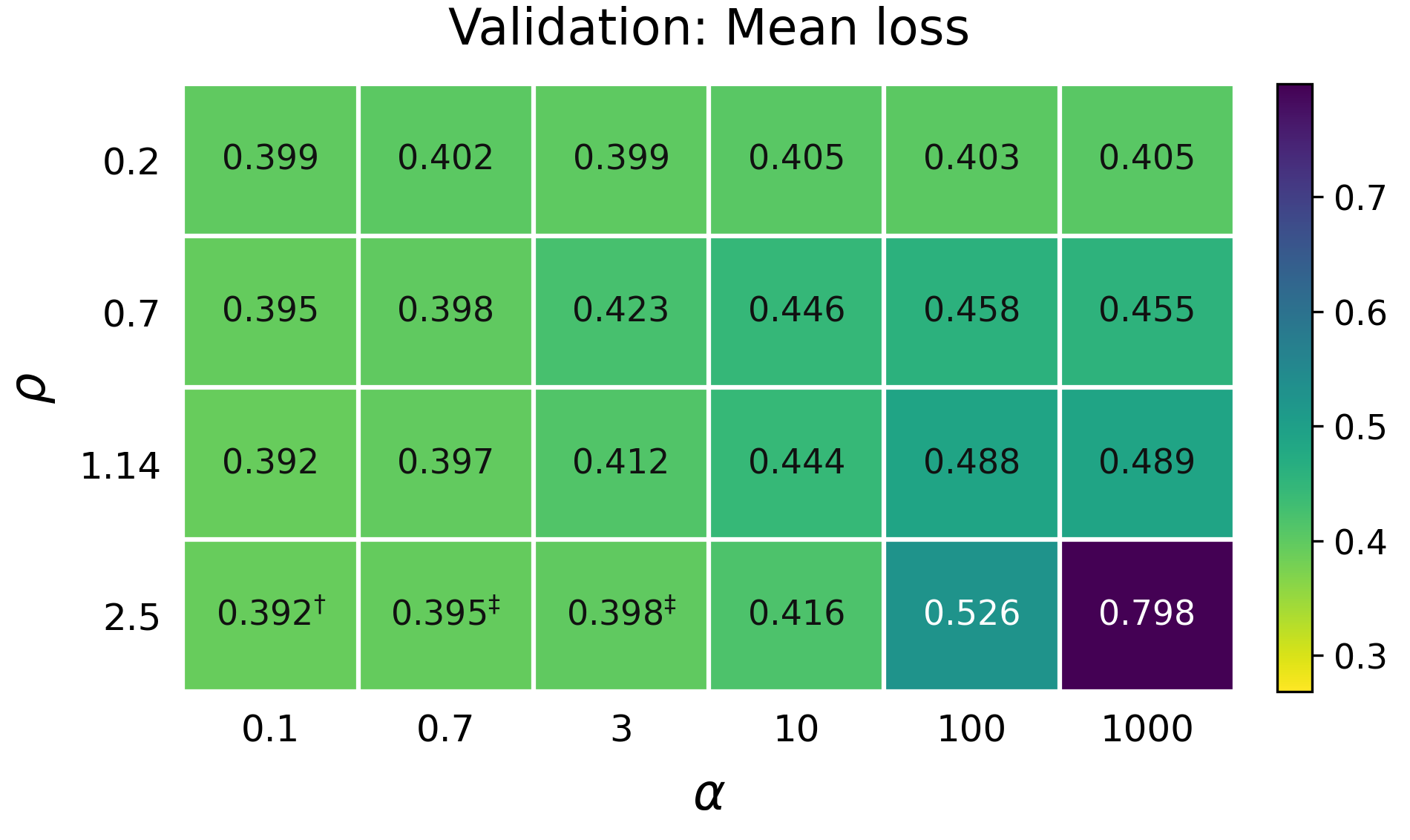}

        \small (b) Val
    \end{minipage}

    \caption{
    Training and validation mean loss on UTKFace for different
values of the tolerance $\rho$ and $\alpha$,}
    \label{fig:mean_vary}
\end{figure*}

In Figure \ref {fig:mean_vary} we further examine how the pointwise tolerance $\rho$ affects
average performance. The training and validation mean-loss
heatmaps show that, at $\rho=0.2$, mean loss remains relatively
stable across the displayed values of $\alpha$. At larger values
of $\rho$, increasing $\alpha$ produces a greater departure
from the ERM mean. This effect is particularly pronounced at
$\rho=2.5$, where larger values of $\alpha$ increase both
training and validation mean loss. Together with the mean--tail
comparison, these results illustrate how $\rho$ and $\alpha$
jointly affect the balance between average performance and
upper-tail behavior.

%% file: 7.Appendix_Proofs.tex
\section{Mathematical Proofs}

\subsection{Notation}
We summarize the optimization problems used in the paper:
\begin{align*}
    &R^*                            &&\text{: optimal value of the resilient problem (PWR), \eqref{PWR}} \\
    &P^*(u),\; D^*(u)               &&\text{: optimal primal and dual values of the relaxed problem \eqref{PWR_u} for a fixed } u \\
    &R^*_\theta                     &&\text{: optimal value of the parameterized resilient problem} \\
    &\hat{P}^*_\theta,\; \hat{D}^*_\theta &&\text{: optimal values of the parameterized empirical primal and dual problems} \\
    &J(f),\; \hat{J}(\theta)        &&\text{: slack-eliminated population and empirical objectives (Lemma~\ref{lem:slack_elimination})}
\end{align*}

\subsection{Discussion of the Convexity Assumption}
\label{proof:convexityofproblem}
In many learning problems the loss is convex in $f$.
Standard examples include cross-entropy, mean squared error, etc.
Convexity is preserved under nonnegative combinations \citep[Chap. 2.1.4, 3.1]{boyd2004},
and this extends to integrals and expectations: if $f \mapsto \ell(f(\bm{x}), y)$ is convex
for every $(\bm{x}, y)$, then by linearity and monotonicity of the integral,
$f \mapsto \mathbb{E}_{\mathcal{D}}[\ell(f(\bm{x}), y)]$ is convex as well.
Finally, consider the constraint
\[
    \ell(f(\bm{x}), y) - u(\bm{x}, y) \leq \rho
    \quad \text{for } (\bm{x}, y) \in \mathcal{D} \text{ a.e.}
\]
The left-hand side is the sum of a function that is convex in $f$ and a function that is
linear (i.e. affine) in $u$, so it is jointly convex in $(f, u)$. Hence the set of pairs
$(f, u)$ satisfying the constraint is convex, and for fixed $u$ the set of feasible
functions $f$ is convex as well.

Therefore, combining these elements motivates the assumption.

\paragraph{Convexity of the value function.}
Let $u_1,u_2\in\mathcal U$ with $P^\star(u_1),P^\star(u_2)<\infty$, let $t\in[0,1]$, and let
$f_1,f_2\in\mathcal F$ be feasible for \eqref{PWR_u} at $u_1$ and $u_2$, respectively. The function
$f_t=tf_1+(1-t)f_2$ belongs to $\mathcal F$, and by convexity of the loss,
\[
    \ell(f_t(\bm{x}),y)
    \le
    t\,\ell(f_1(\bm{x}),y) + (1-t)\,\ell(f_2(\bm{x}),y)
    \le
    \rho + t\,u_1(\bm{x},y) + (1-t)\,u_2(\bm{x},y)
    \quad \text{a.e.}
\]
Hence $f_t$ is feasible at $tu_1+(1-t)u_2$, and
\[
    P^\star\big(tu_1+(1-t)u_2\big)
    \le
    \mathbb E\big[\ell(f_t(\bm{x}),y)\big]
    \le
    t\,\mathbb E\big[\ell(f_1(\bm{x}),y)\big] + (1-t)\,\mathbb E\big[\ell(f_2(\bm{x}),y)\big].
\]
Taking the infimum over feasible $f_1$ and $f_2$ gives
$P^\star(tu_1+(1-t)u_2)\le tP^\star(u_1)+(1-t)P^\star(u_2)$. Note that convexity is required of the
loss as a function of the model output, not of the network parameters; it therefore holds for the
functional problem but not, in general, for $\mathcal F_\Theta$.

\subsection{Proof of Proposition~\ref{prop:lagrange_sub}}
\label{proof:lagrangiansubdiff}
\begin{proof}
    Fix a relaxation \(u\in\mathcal U\), and suppose strong duality holds for
    \eqref{PWR_u}. Let \(\lambda^\star\in\Lambda_+\) be an optimal dual multiplier for this fixed-relaxation problem. For any other relaxation \(v\in\mathcal U\), weak duality gives
    \[
        P^\star(v)
        \geq
        \inf_{f\in\mathcal F}\mathcal L(f,\lambda^\star;v),
    \]
    since for every \(f\) feasible at \(v\) the constraint term is nonpositive, so that \(\mathcal L(f,\lambda^\star;v)\le\mathbb E[\ell(f(\bm{x}),y)]\) (if no \(f\) is feasible, \(P^\star(v)=+\infty\) and there is nothing to prove).
    By definition of the Lagrangian,
    \[
        \mathcal L(f,\lambda^\star;v)
        =
        \mathbb E[\ell(f(\bm{x}),y)]
        +
        \mathbb E\left[
            \lambda^\star(\bm{x},y)
            \big(
                \ell(f(\bm{x}),y)-\rho-v(\bm{x},y)
            \big)
        \right].
    \]

    We now separate the dependence on \(v\) from the dependence on \(u\). Starting from
    \[
        \mathcal L(f,\lambda^\star;v)
        =
        \mathbb E[\ell(f(\bm{x}),y)]
        +
        \mathbb E\left[
            \lambda^\star(\bm{x},y)
            \big(
                \ell(f(\bm{x}),y)-\rho-v(\bm{x},y)
            \big)
        \right],
    \]
    we add and subtract \(u(\bm{x},y)\) inside the constraint term:
    \[
        \ell(f(\bm{x}),y)-\rho-v(\bm{x},y)
        =
        \ell(f(\bm{x}),y)-\rho-u(\bm{x},y)
        +
        u(\bm{x},y)-v(\bm{x},y).
    \]
    This can be rewritten as
    \[
        \ell(f(\bm{x}),y)-\rho-v(\bm{x},y)
        =
        \ell(f(\bm{x}),y)-\rho-u(\bm{x},y)
        -
        \big(v(\bm{x},y)-u(\bm{x},y)\big).
    \]
    Substituting this into the Lagrangian gives
    \begin{align*}
        \mathcal L(f,\lambda^\star;v)
        =&\;
        \mathbb E[\ell(f(\bm{x}),y)]
        +
        \mathbb E\left[
            \lambda^\star(\bm{x},y)
            \left(
                \ell(f(\bm{x}),y)-\rho-u(\bm{x},y)
                -
                \big(v(\bm{x},y)-u(\bm{x},y)\big)
            \right)
        \right] \\
        =&\;
        \mathbb E[\ell(f(\bm{x}),y)]
        +
        \mathbb E\left[
            \lambda^\star(\bm{x},y)
            \big(
                \ell(f(\bm{x}),y)-\rho-u(\bm{x},y)
            \big)
        \right] \\
        &\quad
        -
        \mathbb E\left[
            \lambda^\star(\bm{x},y)
            \big(v(\bm{x},y)-u(\bm{x},y)\big)
        \right],
    \end{align*}
    where all terms are finite because \(\lambda^\star\) is integrable and \(\ell\), \(u\), \(v\) are bounded.
    The first two terms are exactly \(\mathcal L(f,\lambda^\star;u)\). Therefore,
    \[
        \mathcal L(f,\lambda^\star;v)
        =
        \mathcal L(f,\lambda^\star;u)
        -
        \mathbb E\left[
            \lambda^\star(\bm{x},y)
            \big(v(\bm{x},y)-u(\bm{x},y)\big)
        \right].
    \]
    Taking the infimum over \(f\in\mathcal F\) gives
    \begin{equation}
        \inf_{f\in\mathcal F}\mathcal L(f,\lambda^\star;v)
        =
        \inf_{f\in\mathcal F}\mathcal L(f,\lambda^\star;u)
        -
        \mathbb E\left[
            \lambda^\star(\bm{x},y)
            \big(v(\bm{x},y)-u(\bm{x},y)\big)
        \right].
        \label{eq:lagrangian_shift}
    \end{equation}
    Because \(\lambda^\star\) is dual optimal for \eqref{PWR_u} and strong duality holds,
    \[
        \inf_{f\in\mathcal F}\mathcal L(f,\lambda^\star;u)
        =
        P^\star(u).
    \]
    Therefore,
    \[
        P^\star(v)
        \geq
        P^\star(u)
        -
        \mathbb E\left[
            \lambda^\star(\bm{x},y)
            \big(v(\bm{x},y)-u(\bm{x},y)\big)
        \right].
    \]

    Using the inner product notation,
    \[
        P^\star(v)
        \geq
        P^\star(u)
        +
        \langle -\lambda^\star, v-u\rangle.
    \]
    Since this inequality holds for every \(v\in\mathcal U\), by the definition of the subdifferential,
    \[
        -\lambda^\star\in \partial P^\star(u).
    \]
\end{proof}

\subsection{Proof of Proposition~\ref{prop:equilibrium}}
\label{proof:equilibrium}
\begin{proof}
    Write \(\mathcal L_R(f,u,\lambda):=\mathcal L(f,\lambda;u)+h(u)\) for the Lagrangian of \eqref{PWR}.
    Since \((f^\star,u^\star)\) solves \eqref{PWR}, \(f^\star\) is feasible for \eqref{PWR_u} at \(u^\star\), so
    \(R^\star=\mathbb E[\ell(f^\star(\bm{x}),y)]+h(u^\star)\ge P^\star(u^\star)+h(u^\star)\ge R^\star\),
    i.e., \(P^\star(u^\star)=R^\star-h(u^\star)\).

    \textbf{(i)} Using weak duality, the definition of \(\mathcal L_R\), and the zero-gap assumption,
    \begin{align*}
        P^\star(u^\star)
        &\ge
        \inf_{f\in\mathcal F}\mathcal L(f,\lambda^\star;u^\star)
        =
        \inf_{f\in\mathcal F}\mathcal L_R(f,u^\star,\lambda^\star) - h(u^\star) \\
        &\ge
        \inf_{f\in\mathcal F,\,u\in\mathcal U}\mathcal L_R(f,u,\lambda^\star) - h(u^\star)
        =
        R^\star - h(u^\star)
        =
        P^\star(u^\star).
    \end{align*}
    All inequalities are therefore equalities: \(\lambda^\star\) attains \(D^\star(u^\star)\), and \(D^\star(u^\star)=P^\star(u^\star)\).

    \textbf{(ii)} By (i), Proposition~\ref{prop:lagrange_sub} applies at \(u^\star\) and gives
    \(-\lambda^\star\in\partial P^\star(u^\star)\). For the second inclusion, let \(v\in\mathcal U\).
    By \eqref{eq:lagrangian_shift} with \(u=u^\star\),
    \[
        R^\star
        \le
        \inf_{f\in\mathcal F}\mathcal L_R(f,v,\lambda^\star)
        =
        \inf_{f\in\mathcal F}\mathcal L(f,\lambda^\star;v) + h(v)
        =
        P^\star(u^\star) - \langle\lambda^\star, v-u^\star\rangle + h(v).
    \]
    Substituting \(R^\star=P^\star(u^\star)+h(u^\star)\) yields \(h(v)\ge h(u^\star)+\langle\lambda^\star, v-u^\star\rangle\)
    for all \(v\in\mathcal U\), i.e., \(\lambda^\star\in\partial h(u^\star)\). Hence
    \(\lambda^\star\in\partial h(u^\star)\cap\big(-\partial P^\star(u^\star)\big)\).

    \textbf{Separable \(h\).} Let \(A\) be measurable and \(t>0\). Taking \(v=u^\star+t\,\mathbbm{1}_A\in\mathcal U\)
    in the last inequality and dividing by \(t\) gives
    \(\mathbb E\big[\mathbbm{1}_A\,(\tilde h(u^\star+t)-\tilde h(u^\star))/t\big]\ge\mathbb E[\mathbbm{1}_A\lambda^\star]\).
    The difference quotients are bounded, because \(u^\star\) is bounded and \(\tilde h\) is convex, and they
    converge to \(\tilde h'(u^\star)\). By dominated convergence,
    \(\mathbb E[\mathbbm{1}_A\,\tilde h'(u^\star)]\ge\mathbb E[\mathbbm{1}_A\lambda^\star]\) for every \(A\), so
    \(\lambda^\star\le\tilde h'(u^\star)\) a.e. If \(A\subseteq\{u^\star\ge c\}\) for some \(c>0\), the choice
    \(t\in(-c,0)\) is also allowed and gives the reverse inequality, so \(\lambda^\star=\tilde h'(u^\star)\)
    a.e.\ on \(\{u^\star\ge c\}\) for every \(c>0\), hence on \(\{u^\star>0\}\). On \(\{u^\star=0\}\) we obtain
    \(0\le\lambda^\star\le\tilde h'(0)\). For the quadratic cost, \(\tilde h'(s)=\alpha s\) and \(\tilde h'(0)=0\),
    so \(\lambda^\star=\alpha u^\star\).
\end{proof}

\subsection{Proof of Lemma~\ref{lem:explicit_multiplier}}
\label{proof:explicitmultiplier}
\begin{proof}
    Write \(\ell^\star(\bm{x},y):=\ell(f^\star(\bm{x}),y)\), and define on \([-B,B]\)
    \[
        \varphi(t) := t + \tilde h\big((t-\rho)_+\big).
    \]
    The function \(\varphi\) is convex and nondecreasing, because \(\tilde h\) is convex and nondecreasing and
    \(t\mapsto(t-\rho)_+\) is convex. It is Lipschitz on \([-B,B]\) with constant \(1+\Lambda_{\max}\). It is
    differentiable at every \(t\neq\rho\) with \(\varphi'(t)=1+\tilde h'\big((t-\rho)_+\big)\mathbbm{1}\{t>\rho\}\),
    and at \(t=\rho\) if and only if \(\tilde h'(0)=0\). By assumption, \(\varphi\) is therefore differentiable at
    \(\ell^\star(\bm{x},y)\) for a.e.\ \((\bm{x},y)\), with \(\varphi'(\ell^\star)=1+\lambda^\star\). Also,
    \(0\le\lambda^\star\le\tilde h'\big((B-\rho)_+\big)=\Lambda_{\max}\), because \(\tilde h'\) is nondecreasing and
    \(u^\star\le(B-\rho)_+\).

    \textbf{Step 1: \(f^\star\) minimizes the weighted loss.} By Lemma~\ref{lem:slack_elimination}, \(f^\star\) minimizes
    \(J(f)=\mathbb E[\varphi(\ell(f(\bm{x}),y))]\) over \(\mathcal F\). Fix \(f\in\mathcal F\), let \(t\in(0,1]\), and let
    \(f_t:=(1-t)f^\star+tf\in\mathcal F\). With \(\Delta(\bm{x},y):=\ell(f(\bm{x}),y)-\ell^\star(\bm{x},y)\), convexity
    of the loss gives \(\ell(f_t(\bm{x}),y)\le\ell^\star+t\Delta\), and since \(\varphi\) is nondecreasing,
    \[
        0
        \le
        \frac{J(f_t)-J(f^\star)}{t}
        \le
        \mathbb E\left[\frac{\varphi(\ell^\star+t\Delta)-\varphi(\ell^\star)}{t}\right].
    \]
    The integrand is bounded by \((1+\Lambda_{\max})|\Delta|\le 2B(1+\Lambda_{\max})\), because \(\ell^\star+t\Delta\)
    is a convex combination of values in \([-B,B]\). It converges a.e.\ to \(\varphi'(\ell^\star)\Delta=(1+\lambda^\star)\Delta\)
    as \(t\downarrow 0\). By dominated convergence,
    \[
        \mathbb E\Big[(1+\lambda^\star)\,\ell(f(\bm{x}),y)\Big]
        \ge
        \mathbb E\Big[(1+\lambda^\star)\,\ell^\star(\bm{x},y)\Big]
        \qquad \text{for all } f\in\mathcal F.
    \]

    \textbf{Step 2: \(u^\star\) minimizes the slack part.} For a.e.\ \((\bm{x},y)\), \(u^\star\) minimizes
    \(s\mapsto\tilde h(s)-\lambda^\star s\) over \(s\ge 0\). On \(\{\ell^\star>\rho\}\) we have \(u^\star>0\) and
    \(\lambda^\star=\tilde h'(u^\star)\), which is the optimality condition of this convex function. On
    \(\{\ell^\star\le\rho\}\) we have \(u^\star=0\) and \(\lambda^\star=0\), and \(\tilde h(s)\ge\tilde h(0)=0\). Hence
    \(\mathbb E[\tilde h(u)-\lambda^\star u]\ge\mathbb E[\tilde h(u^\star)-\lambda^\star u^\star]\) for all \(u\in\mathcal U\).

    \textbf{Step 3: zero duality gap.} For any \(f\in\mathcal F\) and \(u\in\mathcal U\), Steps 1 and 2 give
    \begin{align*}
        \mathcal L(f,\lambda^\star;u)+h(u)
        &=
        \mathbb E\Big[(1+\lambda^\star)\,\ell(f(\bm{x}),y)\Big]
        - \mathbb E[\lambda^\star\rho]
        + \mathbb E\Big[\tilde h(u)-\lambda^\star u\Big] \\
        &\ge
        \mathbb E\Big[(1+\lambda^\star)\,\ell^\star\Big]
        - \mathbb E[\lambda^\star\rho]
        + \mathbb E\Big[\tilde h(u^\star)-\lambda^\star u^\star\Big] \\
        &=
        \mathbb E[\ell^\star] + h(u^\star)
        + \mathbb E\Big[\lambda^\star\big(\ell^\star-\rho-u^\star\big)\Big]
        =
        R^\star,
    \end{align*}
    because \(\lambda^\star(\ell^\star-\rho-u^\star)=0\) a.e.: on \(\{\ell^\star>\rho\}\), \(u^\star=\ell^\star-\rho\),
    and elsewhere \(\lambda^\star=0\). Taking the infimum over \((f,u)\) gives
    \(\inf_{f,u}\{\mathcal L(f,\lambda^\star;u)+h(u)\}\ge R^\star\). The reverse inequality is weak duality, so the
    gap is zero. For the quadratic cost, the tie set needs no assumption since \(\tilde h'(0)=0\), and
    \(\lambda^\star=\alpha u^\star\). For the linear cost, \(\lambda^\star=\alpha\,\mathbbm{1}\{\ell^\star>\rho\}\).
\end{proof}

\subsection{Proof of Theorem~\ref{thm:primalvsdualrelationship}}
\label{proof:problemgap}
\begin{assumption}[Lipschitz Continuity]
\label{ass_lipschitz_cont}
The loss is Lipschitz continuous with respect to the function outputs. That is, for all $z, z'$ and all $y$:
\begin{equation*}
    \left|\ell(z, y) - \ell(z', y)\right| \leq K \left|z - z'\right|
\end{equation*}
where $K > 0$ is the Lipschitz constant. For the squared loss this holds on bounded outputs and labels, with $K=2\sup_{z,y}|z-y|$.
\end{assumption}

We first show that the slack and the multipliers can be eliminated.

\begin{lemma}[Slack elimination]
\label{lem:slack_elimination}
    For $f\in\mathcal F$ let $u_f(\bm{x},y):=\big(\ell(f(\bm{x}),y)-\rho\big)_+$. Then $u_f\in\mathcal U$, $(f,u_f)$ is
    feasible for \eqref{PWR}, and $h(u_f)\le h(u)$ for every $u\in\mathcal U$ such that $(f,u)$ is feasible. Consequently,
    \[
        R^\star = \inf_{f\in\mathcal F} J(f),
        \qquad
        J(f) := \mathbb E\big[\ell(f(\bm{x}),y)\big] + h(u_f),
    \]
    and if $(f^\star,u^\star)$ solves \eqref{PWR}, so does $(f^\star,u_{f^\star})$. For separable $h$,
    $J(f)=\mathbb E\big[\ell(f(\bm{x}),y)+\psi(\ell(f(\bm{x}),y))\big]$ with $\psi(t)=\tilde h((t-\rho)_+)$. The same
    statements hold with $\mathcal F$ replaced by $\mathcal F_\Theta$, and with $\mathcal D$ replaced by the empirical
    distribution of the sample and $h$ by $\hat h$. In particular,
    \[
        R^\star_\theta = \inf_{\theta\in\Theta} J(f_\theta),
        \qquad
        \hat{P}^\star_\theta = \inf_{\theta\in\Theta} \hat{J}(\theta),
        \qquad
        \hat{J}(\theta) := \frac{1}{N}\sum_{i=1}^N
        \Big[\ell(f_\theta(\bm{x}_i),y_i) + \psi\big(\ell(f_\theta(\bm{x}_i),y_i)\big)\Big],
    \]
    where $R^\star_\theta$ is the optimal value of \eqref{PWR} with $\mathcal F$ replaced by $\mathcal F_\Theta$.
\end{lemma}

\begin{proof}
    Since $0\le u_f\le(B-\rho)_+$ and $u_f$ is measurable, $u_f\in\mathcal U$, and $\ell(f(\bm{x}),y)\le\rho+u_f(\bm{x},y)$
    by construction. If $(f,u)$ is feasible, then $u\ge\ell(f(\bm{x}),y)-\rho$ and $u\ge 0$ a.e., so $u\ge u_f$ a.e.\ and
    $h(u)\ge h(u_f)$ because $h$ is nondecreasing. Hence, for fixed $f$, the infimum over feasible $u$ equals $J(f)$, and
    $(f^\star,u_{f^\star})$ is no worse than $(f^\star,u^\star)$. The parameterized and empirical statements follow from
    the same argument; for the empirical problem, note that
    $\max_{\bm{\lambda}\ge 0}\hat{\mathcal L}(\theta,\bm{u},\bm{\lambda})$ equals
    $\frac{1}{N}\sum_i\ell(f_\theta(\bm{x}_i),y_i)+\hat h(\bm{u})$ if $u_i\ge\ell(f_\theta(\bm{x}_i),y_i)-\rho$ for all $i$,
    and $+\infty$ otherwise.
\end{proof}

\subsubsection{Bounding the parametrization error}
\label{lem:paramgap}
Here we establish the relationship between the unparameterized and the parameterized resilient problems.

\textbf{Lower Bound:}
Because $f_{\theta} \in \mathcal{F}_{\Theta} \subseteq \mathcal{F}$ (Assumption~\ref{ass:approx}), and the minimum over a subset can only be higher or the same as the minimum over the entire function space, we have

\begin{equation}
    R^\star_\theta \geq R^\star
    \label{eq:paramlower}
\end{equation}

\textbf{Upper Bound:} We obtain the upper bound by building a feasible point of the parameterized problem from the solution $(f^\star,u^\star)$ of \eqref{PWR}. From the $\epsilon$-approximation property of the parametrization (Assumption~\ref{ass:approx}), there exists $\bar\theta \in \Theta$ such that $\left|f_{\bar\theta}(\bm{x})-f^\star(\bm{x})\right| \leq \epsilon$ for all $\bm{x}$. Following our assumption that the loss is Lipschitz continuous (Assumption~\ref{ass_lipschitz_cont}) we bound the loss difference pointwise as

\begin{equation}
    \left|\ell\left(f_{\bar\theta}(\bm{x}), y\right)-\ell(f^\star(\bm{x}), y)\right| \leq K \left|f_{\bar\theta}(\bm{x}) -f^\star(\bm{x})\right| \leq K\epsilon
    \quad \text{for all } (\bm{x},y).
    \label{eq:lipupper0}
\end{equation}

Hence $\ell(f_{\bar\theta}(\bm{x}),y)\le\ell(f^\star(\bm{x}),y)+K\epsilon\le\rho+u^\star(\bm{x},y)+K\epsilon$ a.e., so $u = u^{\star} + K \epsilon \mathbbm{1}$ and $f_{\bar\theta}$ are feasible variables for the parameterized problem. Its objective value bounds $R^\star_\theta$:

\begin{equation}
\begin{aligned}
    R^\star_\theta
    &\leq \mathbb{E}_{\mathcal{D}}\left[\ell(f_{\bar\theta}(\bm{x}), y)\right] + h(u^{\star} +K \epsilon  \mathbbm{1})
    \leq \mathbb{E}_{\mathcal{D}}\left[\ell(f^\star(\bm{x}), y)\right] + K\epsilon + h(u^{\star} +K \epsilon  \mathbbm{1}) \\
    &= R^{\star} - h(u^{\star} )+h(u^{\star} + K \epsilon  \mathbbm{1}) + K \epsilon
\end{aligned}
\label{eq:paramupper}
\end{equation}

To complete this step, combining the lower bound \eqref{eq:paramlower} and the upper bound \eqref{eq:paramupper}, we have

\begin{equation}
    R^{\star} \leq R^\star_\theta \leq   R^{\star} - h(u^{\star} )+h(u^{\star} + K \epsilon \mathbbm{1}) + K \epsilon
    \label{eq:paramboth}
\end{equation}
This argument uses neither convexity nor strong duality.

\subsubsection{Bounding the estimation error}
\label{proof:estimationgap}
Here we relate the parameterized empirical problem to the parameterized statistical problem. By Lemma~\ref{lem:slack_elimination}, both are minimizations over the same set $\Theta$:
\begin{equation}
    R^\star_\theta = \inf_{\theta\in\Theta} J(f_\theta),
    \qquad
    \hat{P}^\star_\theta = \inf_{\theta\in\Theta} \hat{J}(\theta).
\end{equation}
Then, following \cite{chamon2020probably}, we use that for any two functions $a$ and $b$ on the same set, $\left|\inf a - \inf b\right| \le \sup\left|a - b\right|$. This gives

\begin{equation}
    \left| R^\star_\theta - \hat{P}^\star_\theta \right|
    \leq
    \sup_{\theta\in\Theta} \left| J(f_\theta) - \hat{J}(\theta) \right| .
\end{equation}

The objective splits into the loss term and the slack-cost term:

\begin{equation}
\begin{aligned}
    \left| J(f_\theta) - \hat{J}(\theta) \right|
    &\leq
    \left| \mathbb{E} \left[ \ell(f_{\theta}(\bm{x}), y) \right] - \frac{1}{N} \sum_{n=1}^N \ell(f_{\theta}(\bm{x}_n), y_n) \right| \\
    &\quad +
    \left|
        \mathbb{E} \left[ \psi\big(\ell(f_\theta(\bm{x}), y)\big) \right]
        - \frac{1}{N} \sum_{n=1}^N \psi\big(\ell(f_\theta(\bm{x}_n), y_n)\big)
    \right|.
\end{aligned}
\end{equation}

By invoking the uniform convergence bound from Assumption~\ref{ass:ugc} \citep[Sec. 3.4]{vapnik2013nature} \citep[Thm.~12]{BartlettMendelson2002}, the first term is at most $\zeta(N,\delta)$, where $\zeta$ bounds the uniform deviation of the empirical loss from its expectation, and the second is at most $\Lambda_{\max} \cdot \zeta_2(N,\delta)$, where $\zeta_2$ bounds the deviation of the slack-cost term. Hence, with probability at least $1 - \delta$,

\begin{equation}
    \left| R^\star_\theta - \hat{P}^\star_\theta \right| \leq \zeta(N,\delta) + \Lambda_{\max} \cdot \zeta_2(N,\delta).
    \label{eq:estimgap}
\end{equation}

Unlike the case of finitely many statistical constraints \citep{chamon2020probably,NEURIPS2023_e32349fe}, the population and empirical Lagrangians cannot be compared uniformly over the multipliers here: the empirical multipliers are defined only on the sample, and for a distribution without atoms no uniform deviation bound over all bounded $\lambda$ and $u$ can hold. Eliminating $u$ and $\lambda$ first (Lemma~\ref{lem:slack_elimination}) reduces the comparison to the single function class $\{\psi\circ\ell\circ f_\theta\}$.

\paragraph{Difference between Parameterized Empirical problem and Resilient Problem}
We then have
\begin{equation}\label{eq:fullgap1}
    \hat{P}_{\theta}^{\star} - R^{\star} =  \hat{P}_{\theta}^{\star} - R_{\theta}^{\star} + R_{\theta}^{\star} - R^{\star}
\end{equation}
Substituting \eqref{eq:paramboth} and \eqref{eq:estimgap} in \eqref{eq:fullgap1}, we obtain

\begin{equation}
    -\big(\zeta(N,\delta) + \Lambda_{\max} \cdot \zeta_2(N,\delta)\big)
    \le
    \hat{P}_\theta^\star  - R^\star
    \le  h ( u^\star + K\epsilon  \mathbbm{1}) - h(  u^\star )
    + K\epsilon + \zeta(N,\delta) + \Lambda_{\max} \cdot \zeta_2(N,\delta),
\end{equation}
and since $h(u^\star+K\epsilon\mathbbm{1})-h(u^\star)+K\epsilon\ge 0$, this gives the two-sided bound of Theorem~\ref{thm:primalvsdualrelationship}. Finally, by weak duality for the empirical problem,
\begin{equation*}
    \hat{D}^\star_\theta
    = \max_{\bm{\lambda}\ge 0}\,\min_{\theta,\,\bm{u}\ge 0} \hat{\mathcal L}(\theta,\bm{u},\bm{\lambda})
    \le \min_{\theta,\,\bm{u}\ge 0}\,\max_{\bm{\lambda}\ge 0} \hat{\mathcal L}(\theta,\bm{u},\bm{\lambda})
    = \hat{P}^\star_\theta ,
\end{equation*}
so that, with probability at least $1-\delta$, we obtain the combined bound

\begin{equation}
    \hat{\mathrm{D}}_\theta^\star  - R^\star
    \le  h ( u^\star + K\epsilon  \mathbbm{1}) - h(  u^\star )
    + K\epsilon + \zeta(N,\delta) + \Lambda_{\max} \cdot \zeta_2(N,\delta)
\end{equation}

If \eqref{PWR} has no solution, the same argument applies to an $\eta$-optimal pair $(f_\eta,u_\eta)$, letting $\eta\to 0$.

\subsection{Derivation of Reduced Lagrangian}
\label{proof:reducedlagrangian}

Given a distribution $\mathcal{D}$ over $\mathcal{X} \times \mathcal{Y}$, a predictor $f_\theta: \mathcal{X} \to \mathbb{R}$ from the class $\mathcal{F}_\Theta$, a main loss $\ell(f_\theta (x), y)$, and a constraint loss $\ell(f_\theta(x), y) \leq \rho$ almost everywhere under $\mathcal{D}$, we consider the relaxed primal problem:
\subsubsection{For the L2 Slack Penalty:
\texorpdfstring{$\hat{h}(\bm{u}) = \tfrac{\alpha}{2N}\|\bm{u}\|_2^2$}
{h(u) = squared L2 norm}}
\[
\min_{\theta \,\in\, \Theta,\; \bm{u} \ge 0}
\quad
\Bigl\{
   \underbrace{\frac{1}{N}\sum_{i=1}^N[\ell(f_\theta(\bm{x}_i), y_i)]}_{\text{main loss}}
   \;+\;
   \underbrace{\frac{\alpha}{2N} \|\bm{u}\|^2_2}_{\text{slack penalty}}
\Bigr\}
\quad
\text{s.t.} \quad
\underbrace{\ell(f_\theta(\bm{x}_i), y_i)}_{\text{constraint loss}} \leq \rho + u_i \quad \forall  \quad  \text{i}
\]

Introducing dual variables $\lambda_i \ge 0$ for each per-sample constraint, the Lagrangian is
\[
\mathcal{L}(\theta, \bm{u}, \bm{\lambda})
=
\frac{1}{N}\sum_{i=1}^N \ell(f_\theta(\bm{x}_i), y_i)
+
\frac{\alpha}{2N} \|\bm{u}\|_2^2
+
\frac{1}{N}\sum_{i=1}^N \lambda_i \bigl( \ell(f_\theta(\bm{x}_i), y_i) - \rho - u_i \bigr).
\]

Let $\bm{g}(\theta) \in \mathbb{R}^N$ denote the vector of per-sample losses, with entries
$[\bm{g}(\theta)]_i = \ell(f_\theta(\bm{x}_i), y_i)$. In vector form,
\[
\mathcal{L}(\theta, \bm{u}, \bm{\lambda})
=
\frac{1}{N}\mathbf{1}^\top \bm{g}(\theta)
+
\frac{\alpha}{2N} \|\bm{u}\|_2^2
+
\frac{1}{N} \bm{\lambda}^\top \bigl( \bm{g}(\theta) - \rho\mathbf{1} - \bm{u} \bigr).
\]

The Lagrangian is strictly convex in $\bm{u}$, so its minimizer is given by the stationarity condition
\[
\nabla_{\bm{u}} \mathcal{L}
= \frac{\alpha}{N}\bm{u} - \frac{1}{N}\bm{\lambda} = \bm{0}
\quad \Rightarrow \quad
\bm{u}^* = \frac{\bm{\lambda}}{\alpha}.
\]
Since $\bm{\lambda} \ge 0$, we have $\bm{u}^* \ge 0$, so the constraint $\bm{u} \ge 0$ is inactive and
$\bm{u}^*$ is also the minimizer over $\bm{u} \ge 0$. Substituting $\bm{u}^*$ back,
\[
\mathcal{L}^*(\theta, \bm{\lambda})
=
\frac{1}{N}\mathbf{1}^\top \bm{g}(\theta)
+
\frac{\alpha}{2N} \Bigl\|\frac{\bm{\lambda}}{\alpha}\Bigr\|_2^2
+
\frac{1}{N} \bm{\lambda}^\top \Bigl( \bm{g}(\theta) - \rho\mathbf{1} - \frac{\bm{\lambda}}{\alpha} \Bigr)
\]
\[
=
\frac{1}{N}\mathbf{1}^\top \bm{g}(\theta)
+
\frac{1}{N} \bm{\lambda}^\top \bigl( \bm{g}(\theta) - \rho\mathbf{1} \bigr)
+
\frac{\|\bm{\lambda}\|_2^2}{2\alpha N} - \frac{\|\bm{\lambda}\|_2^2}{\alpha N}.
\]
After simplifying, we obtain the reduced Lagrangian
\[
\mathcal{L}^*(\theta, \bm{\lambda})
=
\frac{1}{N}\mathbf{1}^\top \bm{g}(\theta)
+
\frac{1}{N} \bm{\lambda}^\top \bigl( \bm{g}(\theta) - \rho\mathbf{1} \bigr)
-
\frac{1}{2\alpha N}\|\bm{\lambda}\|_2^2 .
\]

Maximizing the reduced Lagrangian over $\bm{\lambda} \ge 0$ coordinatewise,
$\max_{\lambda_i \ge 0}\{\lambda_i(g_i-\rho) - \lambda_i^2/(2\alpha)\} = \tfrac{\alpha}{2}(g_i-\rho)_+^2$,
attained at $\lambda_i = \alpha(g_i-\rho)_+$. Hence
\[
\max_{\bm{\lambda} \ge 0} \mathcal{L}^*(\theta, \bm{\lambda})
=
\frac{1}{N}\sum_{i=1}^N
\Bigl[
\ell(f_\theta(\bm{x}_i), y_i)
+ \frac{\alpha}{2}\bigl(\ell(f_\theta(\bm{x}_i), y_i) - \rho\bigr)_+^2
\Bigr],
\]
in agreement with Lemma~\ref{lem:slack_elimination}, and the maximizing multipliers satisfy
$\lambda_i = \alpha u_i$, as in Lemma~\ref{lem:explicit_multiplier}.

\subsubsection{For the L1 Slack Penalty:
\texorpdfstring{$\hat{h}(\bm{u}) = \tfrac{\alpha}{N}\|\bm{u}\|_1$}{h(u) = L1 norm}}
\label{proof:reducedlagrangian-l1}

We now replace the squared $\ell_2$ slack penalty with an $\ell_1$ penalty:
\[
\min_{\theta \in \Theta,\; \bm{u} \ge 0}
\quad
\Bigl\{
   \underbrace{\frac{1}{N}\sum_{i=1}^N \ell(f_\theta(\bm{x}_i), y_i)}_{\text{main loss}}
   \;+\;
   \underbrace{\frac{\alpha}{N} \|\bm{u}\|_1}_{\text{slack penalty}}
\Bigr\}
\quad
\text{s.t.} \quad
\ell(f_\theta(\bm{x}_i), y_i) \leq \rho + u_i \quad \forall i .
\]

Introducing dual variables $\lambda_i \ge 0$ for each per-sample constraint, and using
$\|\bm{u}\|_1 = \mathbf{1}^\top \bm{u}$ for $\bm{u} \ge 0$, the Lagrangian in vector form is
\[
\mathcal{L}(\theta, \bm{u}, \bm{\lambda})
= \frac{1}{N}\mathbf{1}^\top \bm{g}(\theta)
+ \frac{\alpha}{N}\mathbf{1}^\top \bm{u}
+ \frac{1}{N}\bm{\lambda}^\top\bigl(\bm{g}(\theta) - \rho\mathbf{1} - \bm{u}\bigr).
\]
Collecting the terms that depend on $\bm{u}$:
\[
\mathcal{L}(\theta, \bm{u}, \bm{\lambda})
= \frac{1}{N}\mathbf{1}^\top \bm{g}(\theta)
+ \frac{1}{N}\bm{\lambda}^\top\bigl(\bm{g}(\theta) - \rho\mathbf{1}\bigr)
+ \frac{1}{N}\sum_{i=1}^N (\alpha - \lambda_i)\, u_i .
\]

Unlike the $\ell_2$ case, the Lagrangian is linear in $\bm{u}$, so there is no interior
stationary point. Minimizing  over $u_i \ge 0$ gives
\[
\inf_{u_i \ge 0} \; (\alpha - \lambda_i)\, u_i
=
\begin{cases}
0, & 0 \le \lambda_i \le \alpha, \\
-\infty, & \lambda_i > \alpha,
\end{cases}
\]
with minimizer $u_i^* = 0$ when $\lambda_i < \alpha$, and any $u_i^* \ge 0$ when $\lambda_i = \alpha$.
Hence the dual function is finite only for $\bm{\lambda} \in [0, \alpha]^N$, and on this set
the reduced Lagrangian is
\[
\mathcal{L}^*(\theta, \bm{\lambda})
=
\frac{1}{N}\mathbf{1}^\top \bm{g}(\theta)
+
\frac{1}{N}\bm{\lambda}^\top\bigl(\bm{g}(\theta) - \rho\mathbf{1}\bigr),
\qquad
\bm{\lambda} \in [0, \alpha]^N .
\]

\paragraph{Comparison with the $\ell_2$ penalty.}
The $\ell_2$ penalty adds a quadratic regularizer $-\frac{1}{2\alpha N}\|\bm{\lambda}\|_2^2$
on unbounded multipliers, whereas the $\ell_1$ penalty adds no such term and instead
imposes the box constraint $0 \le \lambda_i \le \alpha$. Since
$\max_{\lambda_i \in [0,\alpha]} \lambda_i(\ell_i - \rho) = \alpha\,(\ell_i - \rho)_+$,
maximizing over $\bm{\lambda}$ recovers the hinge (exact) penalty
\[
\max_{\bm{\lambda} \in [0,\alpha]^N} \mathcal{L}^*(\theta, \bm{\lambda})
=
\frac{1}{N}\sum_{i=1}^N
\Bigl[
\ell(f_\theta(\bm{x}_i), y_i)
+ \alpha\,\bigl(\ell(f_\theta(\bm{x}_i), y_i) - \rho\bigr)_+
\Bigr].
\]
In practice, the dual update becomes a projected step,
$\lambda_i \leftarrow \operatorname{clip}\bigl(\lambda_i + \eta(\ell_i - \rho),\, 0,\, \alpha\bigr)$.

%% file: 8.Appendix_experiments.tex
\section{Additional Results}
\label{appendix:exp-details}
\subsection{Experimental Setup}
\label{sec:experimental_setup}
\begin{table}[t]
    \centering
    \small
    \caption{
    Summary of the numerical experiments. The main text focuses on the
    effect of the resilience parameter; complete implementation details are
    provided in Appendix~\ref{appendix:exp-details}.
    }
    \label{tab:experimental_setups}
    \begin{tabular}{llll}
        \toprule
        Dataset & Task & Loss & $\rho$ \\
        \midrule
         Bike Sharing
        & Demand regression
        & Squared loss
        & $0.1$ \\
        
        UTKFace
        & Age regression
        & Squared loss
        & $2.5$ \\

        ORCA
        & Preference optimization
        & DPO loss
        & $0.3$ \\
        \bottomrule
    \end{tabular}
\end{table}

\paragraph{Bike Sharing.}
Our first regression experiment predicts rental demand on the Bike Sharing
dataset. We use squared loss and compare ERM with PWR, fixing the
pointwise threshold to $\rho=0.1$ while varying the resilience parameter.
PWR uses the $\ell_1$ slack penalty, $\hat{h}(\bm{u})=\tfrac{\alpha}{N}\|\bm{u}\|_1$.
Aggregate results are reported over four random seeds. This dataset provides
a particularly clear example of the mean-tail trade-off induced by PWR.

\paragraph{UTKFace.}
We consider age regression on the UTKFace dataset. Prediction performance is
measured using squared loss, and PWR is trained with pointwise tolerance
values $\rho$ from $0.2$ to $2.5$, using the $\ell_1$ slack penalty,
$\hat{h}(\bm{u})=\tfrac{\alpha}{N}\|\bm{u}\|_1$. We vary the resilience parameter
over a broad range in order to move continuously between solutions close to ERM
and solutions that place increasing emphasis on high-loss examples. Reported
aggregate results are averaged over three random seeds.

\paragraph{ORCA.}
Finally, we apply PWR to Direct Preference Optimization using preference
pairs from the ORCA dataset. Here, the pointwise quantity is the DPO loss
associated with an individual preference pair rather than a regression
error. We fix $\rho=0.3$ and vary the resilience parameter in the same
manner. Here PWR uses the $\ell_2$ slack penalty,
$\hat{h}(\bm{u})=\tfrac{\alpha}{2N}\|\bm{u}\|_2^2$. This setting tests whether
the behavior of PWR persists under a different objective, modality, and model class.

\textbf{System Specifications:}\\
Experiments were performed on an NVIDIA GeForce RTX 3090 GPU with CUDA 12.2 and driver version 535.183.01. While random seeds were fixed and deterministic algorithms were enabled where possible, we note that results may still vary slightly across GPU models.We made use of the cooper optimization github library \citep{gallegoPosada2025cooper}

\FloatBarrier
\subsubsection{Bike Sharing Dataset}
\label{app:bike_sharing}

We predict the number of bikes rented per hour using the Bike Sharing
dataset, a tabular dataset that includes real-world conditions such as
time, day of the week, and weather.

\paragraph{Implementation details.}

We train an MLP with squared-error loss:
\[
    \ell(\hat{y}, y) = (\hat{y} - y)^2.
\]
Training uses 30 epochs and the AdamW optimizer. PWR uses the
primal-dual framework described in Algorithm~\ref{alg:pwr}.
Hyperparameters are summarized in Table~\ref{tab:Bike_hyperparams}.

\begin{table}[htbp]
    \centering
    \caption{Bike Sharing training hyperparameters.}
    \label{tab:Bike_hyperparams}
    \begin{tabular}{@{}ccc@{}}
        \toprule
        \textbf{Batch Size}
        & \textbf{Primal Learning Rate}
        & \textbf{Dual Learning Rate} \\
        \midrule
        64 & $10^{-2}$ & $1$ \\
        \bottomrule
    \end{tabular}
\end{table}

\FloatBarrier
\paragraph{Overall training and validation results.}

Table~\ref{tab:bike_train_val_loss_metrics} reports the final
training and validation mean and maximum losses across four
random seeds. All PWR configurations use $\rho = 0.1$.
Increasing $\alpha$ substantially reduces the maximum training
loss, with an accompanying increase in mean training loss.
These reductions are less consistent on validation data:
PWR achieves the lowest mean validation loss at $\alpha = 0.01$
and the lowest maximum validation loss at $\alpha = 0.5$,
while larger values of $\alpha$ increase mean validation loss.

\begin{table}[htbp]
    \centering
    \caption{
        Final Bike Sharing training and validation losses
    }
    \label{tab:bike_train_val_loss_metrics}
    \resizebox{\linewidth}{!}{%
    \begin{tabular}{@{}lccccc@{}}
        \toprule
        & & \multicolumn{2}{c}{Train}
          & \multicolumn{2}{c}{Validation} \\
        \cmidrule(lr){3-4}
        \cmidrule(lr){5-6}
        Method & $\alpha$ & Mean & Max & Mean & Max \\
        \midrule

        ERM & --
        & $\mathbf{0.0303 \pm 0.0008}$
        & $4.8991 \pm 0.1163$
        & $0.0488 \pm 0.0007$
        & $5.8536 \pm 0.4111$ \\

        \midrule

        DRO-50 & --
        & $0.0305 \pm 0.0008$
        & $4.7343 \pm 0.1548$
        & $0.0491 \pm 0.0004$
        & $5.7687 \pm 0.2321$ \\

        DRO-80 & --
        & $0.0334 \pm 0.0006$
        & $4.2809 \pm 0.3418$
        & $0.0518 \pm 0.0006$
        & $5.7287 \pm 0.4900$ \\

        DRO-90 & --
        & $0.0395 \pm 0.0007$
        & $4.0272 \pm 0.2555$
        & $0.0560 \pm 0.0005$
        & $5.7423 \pm 0.3478$ \\

        \midrule

        PWR & $0.01$
        & $\mathbf{0.0303 \pm 0.0008}$
        & $4.9159 \pm 0.1583$
        & $\mathbf{0.0486 \pm 0.0003}$
        & $5.7980 \pm 0.1651$ \\

        PWR & $0.1$
        & $0.0303 \pm 0.0009$
        & $4.4072 \pm 0.1858$
        & $0.0488 \pm 0.0005$
        & $5.8566 \pm 0.2543$ \\

        PWR & $0.2$
        & $0.0303 \pm 0.0009$
        & $4.0728 \pm 0.1321$
        & $0.0487 \pm 0.0003$
        & $5.9178 \pm 0.1637$ \\

        PWR & $0.5$
        & $0.0306 \pm 0.0008$
        & $3.3053 \pm 0.2253$
        & $0.0492 \pm 0.0001$
        & $\mathbf{5.5684 \pm 0.2142}$ \\

        PWR & $0.7$
        & $0.0309 \pm 0.0008$
        & $3.0132 \pm 0.2400$
        & $0.0495 \pm 0.0004$
        & $5.6138 \pm 0.4768$ \\

        PWR & $0.8$
        & $0.0311 \pm 0.0010$
        & $3.0376 \pm 0.2608$
        & $0.0498 \pm 0.0003$
        & $5.8679 \pm 0.3634$ \\

        PWR & $1$
        & $0.0314 \pm 0.0012$
        & $2.7369 \pm 0.1571$
        & $0.0499 \pm 0.0004$
        & $5.8249 \pm 0.4167$ \\

        PWR & $3$
        & $0.0340 \pm 0.0017$
        & $2.0398 \pm 0.1287$
        & $0.0524 \pm 0.0014$
        & $5.6909 \pm 0.2300$ \\

        PWR & $5$
        & $0.0358 \pm 0.0017$
        & $1.7102 \pm 0.2317$
        & $0.0540 \pm 0.0013$
        & $5.8209 \pm 0.3113$ \\

        PWR & $10$
        & $0.0389 \pm 0.0025$
        & $\mathbf{1.5715 \pm 0.2866}$
        & $0.0567 \pm 0.0013$
        & $5.8281 \pm 0.2045$ \\

        \bottomrule
    \end{tabular}%
    }
\end{table}

\begin{figure}[htbp]
    \centering
    \begin{minipage}[t]{0.49\linewidth}
        \centering
        \includegraphics[width=\linewidth]
        {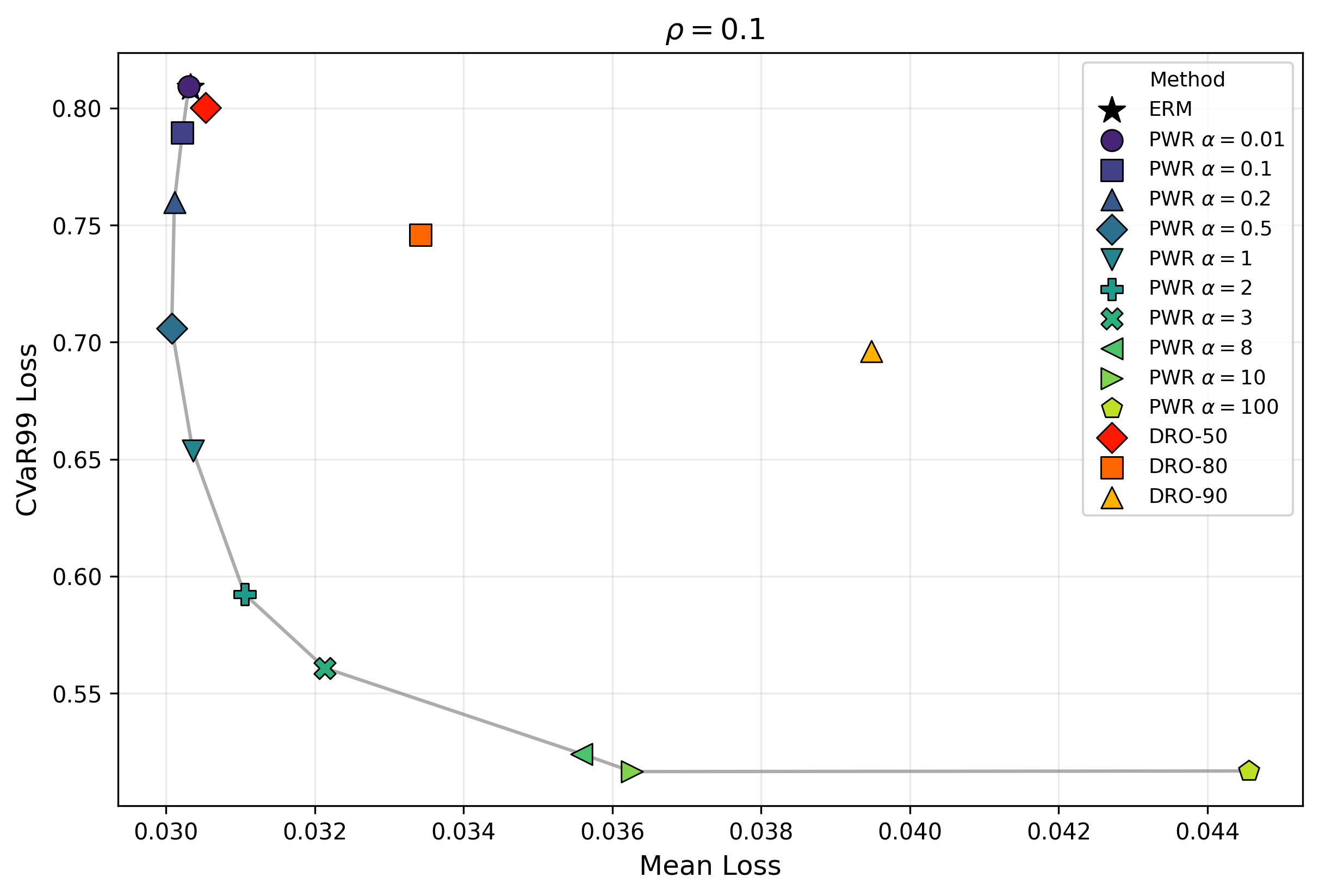}

        \small (a) Training
    \end{minipage}
    \hfill
    \begin{minipage}[t]{0.49\linewidth}
        \centering
        \includegraphics[width=\linewidth]
        {new_images/bike_Val_mean_vs_cvar99_l1_slack_0.1}

        \small (b) Validation
    \end{minipage}
    \caption{
        Mean loss versus $\operatorname{CVaR}_{99}$ on the
        Bike Sharing dataset at $\rho = 0.1$.
    }
    \label{fig:bike_mean_cvar99}
\end{figure}

Figure~\ref{fig:bike_mean_cvar99} complements these results by
showing the relationship between mean loss and
$\operatorname{CVaR}_{99}$ on the training and validation sets.

\FloatBarrier
\paragraph{Training tail loss across time periods.}

\begin{figure}[htbp]
    \centering
    \includegraphics[width=\linewidth]
    {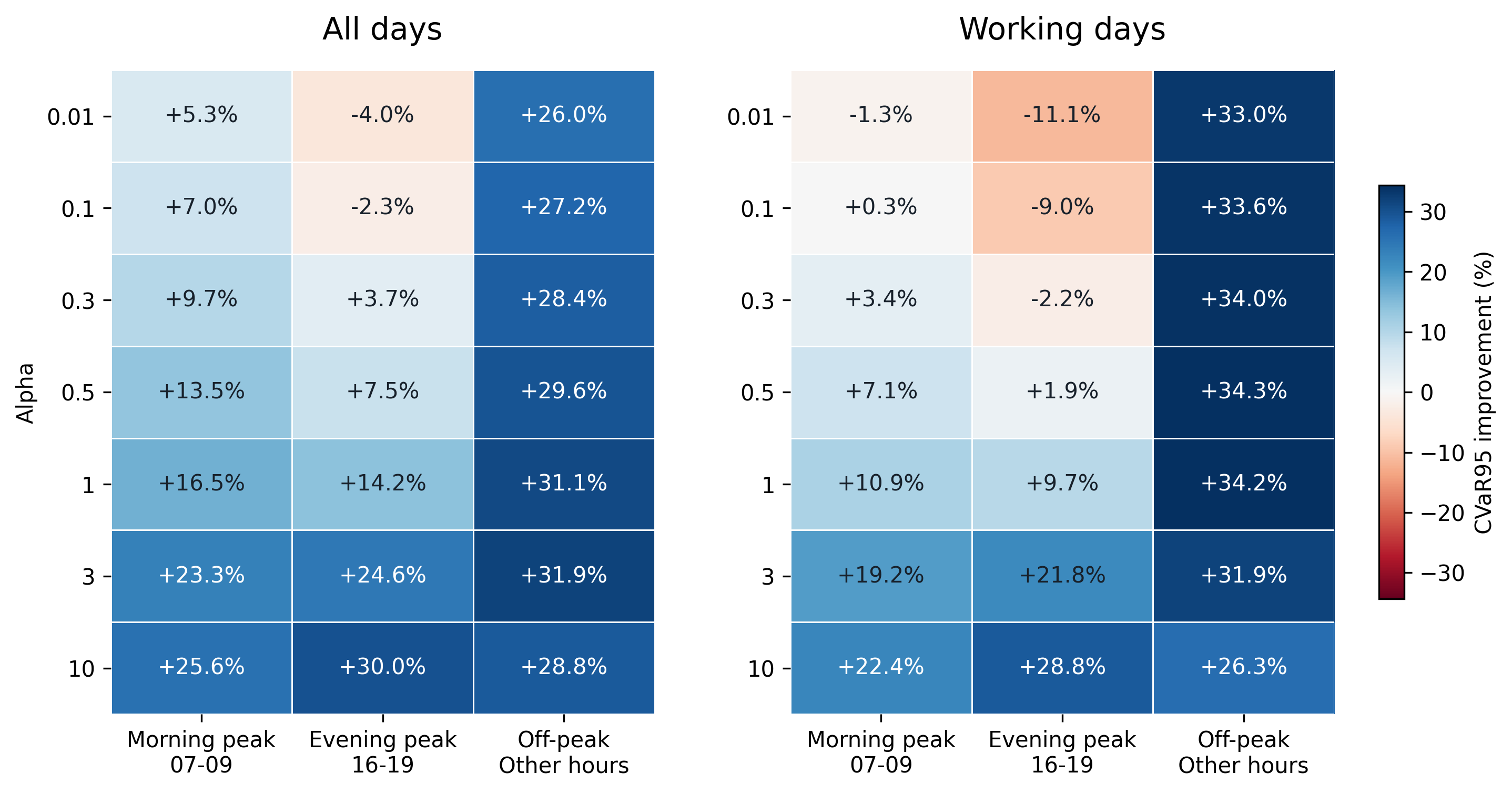}
    \caption{
        Percentage reduction in Bike Sharing training
        $\operatorname{CVaR}_{95}$ for PWR relative to ERM
        across time periods. Positive values indicate lower
        tail loss under PWR.
    }
    \label{fig:bike_train_peak}
\end{figure}

Figure~\ref{fig:bike_train_peak} shows the percentage reduction
in training $\operatorname{CVaR}_{95}$ for PWR relative to ERM
across morning-peak, evening-peak, and off-peak periods.
Results are shown for both all days and working days only.

Off-peak improvements range from approximately $26.0\%$ to
$31.9\%$ across all days and from $26.3\%$ to $34.3\%$ on
working days. Morning- and evening-peak improvements generally
increase with $\alpha$, although some configurations with small
$\alpha$ perform worse than ERM. Off-peak improvements are
generally larger, but this pattern does not hold for every
configuration.

\FloatBarrier

\subsection{Direct Preference Optimization}
\label{appendix:dpo-details}

Direct Preference Optimization (DPO) \citep{rafailov2024directpreferenceoptimizationlanguage} is a recently proposed method for fine-tuning language models directly from human preference feedback, without requiring an intermediate reward model or reinforcement learning step. 

Traditional Reinforcement Learning from Human Feedback (RLHF) involves first training a reward model to imitate human preferences and then fine-tuning the language model via reinforcement learning (typically using Proximal Policy Optimization, PPO) to maximize rewards. 
DPO simplifies this procedure by reframing preference optimization as a direct binary classification problem. Given pairs of responses to the same prompt, one preferred by humans $(y_w)$ and one less preferred $(y_l)$ the model is trained to assign a higher likelihood to the preferred response.

The key insight in DPO is that the language model itself can act as an implicit reward model when appropriately optimized. Rather than learning a separate scalar reward signal, DPO adjusts the model parameters $\theta$ to maximize the relative preference between outputs based on likelihood ratios.

We conduct experiments on the Intel DPO pairs \citep{inteldporca} of the Open ORCA repository \citep{OpenOrca} using StableLM Zephyr-3B~\citep{stabilityai2023stablelmzephyr}. Fine-tuning is performed using the Hugging Face \texttt{trl} (Transformer Reinforcement Learning) library \citep{vonwerra2022trl} and peft \citep{peft}. To minimize hardware requirements, we apply Low-Rank Adaptation (LoRA)~\citep{hu2021loralowrankadaptationlarge}, which reduces trainable parameters via low-rank matrix updates, and 4-bit quantization \citep{dettmers2023qloraefficientfinetuningquantized}.

The DPO regularization coefficient is set to $\beta = 0.1$ across all experiments.  
DPO fine-tunes by solving a binary classification task over human preference pairs, optimizing:

\begin{equation*}
\label{eq:dpoloss}
    \mathcal{L}(\theta) = -\mathbb{E}_{(x,y_w,y_l)}\left[ \log \sigma\left( \beta \log \frac{\pi_\theta(y_w|x)}{\pi_\text{ref}(y_w|x)} - \beta \log \frac{\pi_\theta(y_l|x)}{\pi_\text{ref}(y_l|x)} \right) \right]
\end{equation*}

where $\sigma$ is the logistic function, $\pi_\theta$ is the fine-tuned model, $\pi_\text{ref}$ the reference (base) model, $y_w$ the preferred output, $y_l$ the less preferred one. In PWR, the per-sample loss is the term inside the expectation, evaluated on a single preference pair.
Even under resource-constrained conditions, DPO exhibited stable optimization behavior.

\subsubsection{Implementation Details}

We finetune the language models with the loss in \eqref{eq:dpoloss}.

Training uses 20 epochs, $\rho = 0.3 $,  AdamW optimizer  and the primal-dual PWR framework described in Algorithm~\ref{alg:pwr}.  
Due to GPU memory constraints, we employed gradient accumulation during training with a per-device batch size of 1 and an accumulation step size of 16, resulting in an effective batch size of 16. For evaluation, we used the default test batch size of 8 while using a LoRA rank of 8. \\

Other hyperparameters are summarized in Table~\ref{tab:orca_primal_dual_hyperparams} and \ref{tab:orca_hyperparams} .
\begin{table}[h]
\caption{ORCA learning rates}
\centering
\begin{tabular}{@{}lcc@{}}
\toprule
\textbf{Primal Learning Rate} &  \textbf{Dual Learning Rate }  \\ 
\midrule
5e-6 & 1e-1  \\ 
\bottomrule
\end{tabular}

\label{tab:orca_primal_dual_hyperparams}
\end{table}

\begin{table}[h]
\caption{ORCA training hyperparameters}
\centering
\begin{tabular}{@{}lccccc@{}}
\toprule
\textbf{LoRA alpha } &  \textbf{$\beta$ }  &  \textbf{Warm-up steps}  &  \textbf{LR. Scheduler }  \\ 
\midrule
16 & 0.1 & 200 & Cosine \\ 
 
\bottomrule
\end{tabular}

\label{tab:orca_hyperparams}
\end{table}

\begin{table}[htbp]
\centering
\caption{ORCA validation loss metrics and preference accuracy.}
\label{tab:orca_validation_metrics}
\resizebox{\textwidth}{!}{%
\begin{tabular}{lcrrrr}
\toprule
Method & $\alpha$ & Mean & CVaR99 & Max & Val. accuracy (\%) \\
\midrule
ERM & -- & 0.4073 $\pm$ 0.0024 & 3.5022 $\pm$ 0.0208 & 7.6836 $\pm$ 0.0895 & $82.55 \pm 0.13$ \\
DRO-90 & -- & 0.5854 $\pm$ 0.0043 & 1.1157 $\pm$ 0.0381 & 1.5977 $\pm$ 0.0952 & $79.34 \pm 0.94$ \\
\midrule
PWR & 0.1 & 0.4068 $\pm$ 0.0017 & 3.4081 $\pm$ 0.0367 & 7.6133 $\pm$ 0.2674 & $82.63 \pm 0.18$ \\
PWR & 0.2 & 0.4062 $\pm$ 0.0007 & 3.3431 $\pm$ 0.0383 & 7.4310 $\pm$ 0.1923 & $82.83 \pm 0.26$ \\
PWR & 0.5 & 0.4085 $\pm$ 0.0014 & 3.2102 $\pm$ 0.0616 & 7.1172 $\pm$ 0.0938 & $83.00 \pm 0.42$ \\
PWR & 0.7 & 0.4072 $\pm$ 0.0004 & 3.1661 $\pm$ 0.0323 & 7.2096 $\pm$ 0.2195 & $\mathbf{83.25 \pm 0.20}$ \\
PWR & 0.9 & 0.4084 $\pm$ 0.0017 & 3.0936 $\pm$ 0.0875 & 6.9362 $\pm$ 0.1073 & $82.91 \pm 0.30$ \\
PWR & 1.0 & 0.4099 $\pm$ 0.0011 & 3.1249 $\pm$ 0.0546 & 7.1042 $\pm$ 0.1565 & $83.02 \pm 0.59$ \\
\bottomrule
\end{tabular}
}
\end{table}

\begin{figure}[H]
    \centering
    \begin{minipage}[t]{0.6\textwidth}
        \centering
        \includegraphics[width=\linewidth]
        {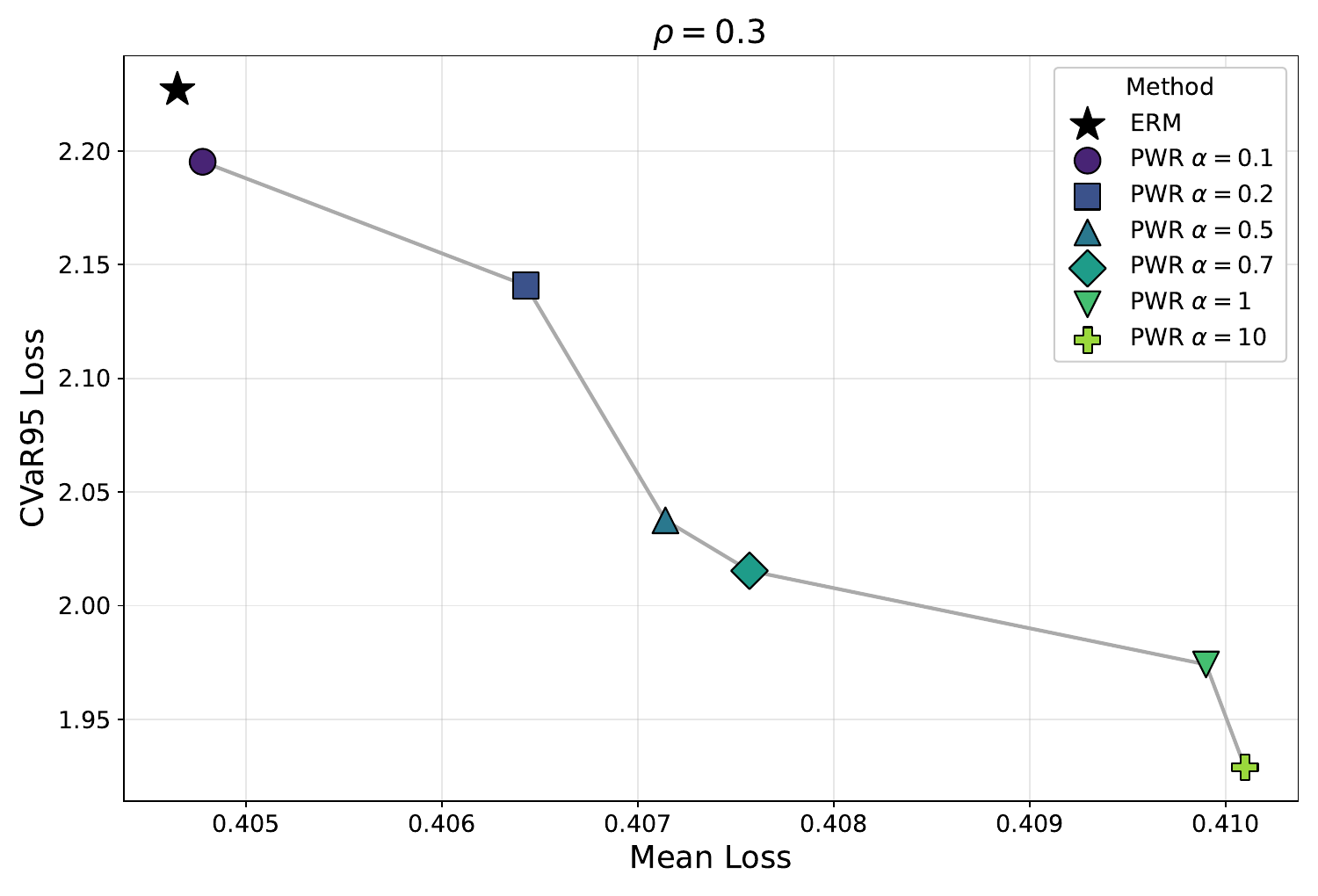}

        \small ORCA ($\rho=0.3$)
    \end{minipage}
    \caption{
        Validation mean loss versus $\operatorname{CVaR}_{95}$ on ORCA for ERM and PWR
        ($\rho = 0.3$).
    }
    \label{fig:orca_mean_cvar}
\end{figure}
Table~\ref{tab:orca_validation_metrics} shows that the low CVaR99 and max loss of DRO-90 do not
translate into good preference accuracy. DRO-90 attains the smallest tail losses, but its
mean loss rises from 0.4073 to 0.5854 and its validation accuracy drops by more than three
points relative to ERM (79.34\% vs.\ 82.55\%), with a noticeably larger variance across seeds.
In other words, DRO reduces the tail by sacrificing average performance.

PWR avoids this trade-off. For every value of $\alpha$, PWR improves on ERM in both CVaR99 and
max loss while keeping the mean loss essentially unchanged (within 0.003 of ERM), and it
matches or exceeds ERM in validation accuracy, reaching 83.25\% at $\alpha = 0.7$. Increasing
$\alpha$ generally lowers the tail losses, with CVaR99 decreasing from 3.41 at $\alpha = 0.1$
to 3.09 at $\alpha = 0.9$. Figure~\ref{fig:orca_mean_cvar} makes this trade-off explicit:
as $\alpha$ increases, PWR moves along a frontier of lower CVaR95 at the cost of a small
increase in mean loss, while ERM sits at the high-tail end of this curve.

\subsection{UTKFace: Additional Details}

We use the cleaned version of the \textbf{UTKFace}
dataset~\citep{zhang2017ageprogressionregressionconditionaladversarial},
available on Kaggle.\footnote{
\url{https://www.kaggle.com/datasets/yuulind/utk-cleaned}}
We focus on age regression, predicting a person's age from
their facial image.

\subsubsection{Implementation Details}

We train a \textbf{CNN} architecture with $\ell_2$ loss:

\[
\ell(\hat{y}, y) = (\hat{y} - y)^2
\]

Training uses 400 epochs, AdamW optimizer, and the primal-dual PWR framework described in Algorithm~\ref{alg:pwr}.  
Hyperparameters are summarized in Table~\ref{tab:UTKFace_hyperparams}.

\begin{table}[t]
\caption{UTKFace training hyperparameters}
\centering
\begin{tabular}{@{}lccc@{}}
\toprule
\textbf{Batch Size}&\textbf{Primal Learning Rate} &  \textbf{Dual Learning Rate }  \\ 
\midrule
128 & 1e-4 & 1e-2  \\ 
\bottomrule
\end{tabular}

\label{tab:UTKFace_hyperparams}
\end{table}

\begin{table}[t]
\centering
\caption{UTKFace training and validation losses for PWR with an $L_1$ slack penalty and $\rho=0.2$, compared with ERM and DRO. Values are mean $\pm$ sample standard deviation. All results use three seeds.}
\label{tab:utk_train_val_loss_metrics_rho_0p2}
\resizebox{\textwidth}{!}{%
\begin{tabular}{lc cccc}
\toprule
& & \multicolumn{2}{c}{Train} & \multicolumn{2}{c}{Validation} \\
\cmidrule(lr){3-4}\cmidrule(lr){5-6}
Method & $\alpha$ & Mean & Max & Mean & Max \\
\midrule
ERM & -- & $0.2729 \pm 0.0031$ & $8.1401 \pm 0.3461$ & $0.3976 \pm 0.0054$ & $7.6254 \pm 0.0717$ \\
\midrule
DRO-50 & -- & $0.2835 \pm 0.0064$ & $7.4754 \pm 0.6662$ & $0.3987 \pm 0.0016$ & $7.0332 \pm 0.2871$ \\
DRO-80 & -- & $0.3392 \pm 0.0111$ & $6.9715 \pm 0.3998$ & $0.4299 \pm 0.0074$ & $6.8040 \pm 0.2150$ \\
DRO-90 & -- & $0.4679 \pm 0.0099$ & $6.5486 \pm 0.3315$ & $0.5169 \pm 0.0095$ & $5.9567 \pm 0.4972$ \\
\midrule
PWR & $0.01$ & $0.2737 \pm 0.0008$ & $7.8401 \pm 0.3798$ & $0.3948 \pm 0.0082$ & $7.7712 \pm 0.5056$ \\
PWR & $0.03$ & $0.2742 \pm 0.0039$ & $7.4360 \pm 0.1448$ & $0.3986 \pm 0.0046$ & $8.0877 \pm 0.3761$ \\
PWR & $0.07$ & $0.2728 \pm 0.0047$ & $7.7797 \pm 0.4429$ & $0.3924 \pm 0.0014$ & $7.6464 \pm 0.1423$ \\
PWR & $0.1$ & $0.2713 \pm 0.0068$ & $7.8202 \pm 1.0814$ & $0.3989 \pm 0.0091$ & $7.7778 \pm 0.2950$ \\
PWR & $0.2$ & $0.2722 \pm 0.0042$ & $7.5867 \pm 0.2423$ & $0.4013 \pm 0.0085$ & $7.3908 \pm 0.3138$ \\
PWR & $0.3$ & $0.2701 \pm 0.0113$ & $7.8301 \pm 0.2806$ & $0.4026 \pm 0.0037$ & $7.5920 \pm 0.1657$ \\
PWR & $0.5$ & $0.2678 \pm 0.0018$ & $7.5682 \pm 0.2259$ & $0.3985 \pm 0.0018$ & $7.7837 \pm 0.3280$ \\
PWR & $0.7$ & $0.2717 \pm 0.0085$ & $7.3788 \pm 0.6472$ & $0.4018 \pm 0.0030$ & $7.7014 \pm 0.3059$ \\
PWR & $1$ & $0.2703 \pm 0.0052$ & $7.0467 \pm 0.3579$ & $0.3938 \pm 0.0063$ & $7.5215 \pm 0.2415$ \\
PWR & $2$ & $0.2674 \pm 0.0039$ & $7.3943 \pm 0.3076$ & $0.4000 \pm 0.0104$ & $7.6538 \pm 0.1926$ \\
PWR & $3$ & $0.2701 \pm 0.0061$ & $7.4806 \pm 0.4615$ & $0.3993 \pm 0.0109$ & $7.5795 \pm 0.2626$ \\
PWR & $5$ & $0.2674 \pm 0.0028$ & $7.2201 \pm 0.4488$ & $0.4014 \pm 0.0028$ & $8.0534 \pm 0.4667$ \\
PWR & $8$ & $0.2725 \pm 0.0026$ & $7.3446 \pm 0.3732$ & $0.4043 \pm 0.0062$ & $7.7730 \pm 0.2333$ \\
PWR & $10$ & $0.2716 \pm 0.0047$ & $7.1161 \pm 0.0700$ & $0.4047 \pm 0.0039$ & $7.8905 \pm 0.2849$ \\
PWR & $100$ & $0.2737 \pm 0.0043$ & $7.2467 \pm 0.3802$ & $0.4026 \pm 0.0111$ & $7.3488 \pm 0.5567$ \\
PWR & $1000$ & $0.2745 \pm 0.0055$ & $7.0560 \pm 0.4196$ & $0.4052 \pm 0.0072$ & $7.6935 \pm 0.3508$ \\
\bottomrule
\end{tabular}%
}
\end{table}

\begin{table}[t]
\centering
\caption{UTKFace training and validation losses for PWR with an $L_1$ slack penalty and $\rho=2.5$, compared with ERM and DRO.}
\label{tab:utk_train_val_loss_metrics_rho_2p5}
\resizebox{\textwidth}{!}{%
\begin{tabular}{lc cccc}
\toprule
& & \multicolumn{2}{c}{Train} & \multicolumn{2}{c}{Validation} \\
\cmidrule(lr){3-4}\cmidrule(lr){5-6}
Method & $\alpha$ & Mean & Max & Mean & Max \\
\midrule
ERM & -- & $0.2729 \pm 0.0031$ & $8.1401 \pm 0.3461$ & $0.3976 \pm 0.0054$ & $7.6254 \pm 0.0717$ \\
\midrule
DRO-50 & -- & $0.2835 \pm 0.0064$ & $7.4754 \pm 0.6662$ & $0.3987 \pm 0.0016$ & $7.0332 \pm 0.2871$ \\
DRO-80 & -- & $0.3392 \pm 0.0111$ & $6.9715 \pm 0.3998$ & $0.4299 \pm 0.0074$ & $6.8040 \pm 0.2150$ \\
DRO-90 & -- & $0.4679 \pm 0.0099$ & $6.5486 \pm 0.3315$ & $0.5169 \pm 0.0095$ & $5.9567 \pm 0.4972$ \\
\midrule
PWR & $0.01$ & $0.2674 \pm 0.0031$ & $6.9252 \pm 0.6077$ & $0.3872 \pm 0.0043$ & $7.4654 \pm 0.2262$ \\
PWR & $0.05$ & $0.2728 \pm 0.0063$ & $7.7222 \pm 0.4802$ & $0.3989 \pm 0.0041$ & $7.8130 \pm 0.2650$ \\
PWR & $0.1$ & $0.2688 \pm 0.0017$ & $7.7160 \pm 0.4430$ & $0.3924 \pm 0.0065$ & $7.8242 \pm 0.1439$ \\
PWR & $0.5$ & $0.2735 \pm 0.0096$ & $8.2970 \pm 0.2099$ & $0.3979 \pm 0.0097$ & $7.5791 \pm 0.2530$ \\
PWR & $1$ & $0.2790 \pm 0.0089$ & $7.0155 \pm 1.3615$ & $0.3990 \pm 0.0011$ & $7.8167 \pm 0.4141$ \\
PWR & $10$ & $0.3362 \pm 0.0056$ & $4.4229 \pm 0.3775$ & $0.4157 \pm 0.0021$ & $7.3282 \pm 0.4730$ \\
PWR & $100$ & $0.5226 \pm 0.0180$ & $3.6537 \pm 0.1941$ & $0.5261 \pm 0.0074$ & $6.4172 \pm 0.6678$ \\
PWR & $1000$ & $0.7984 \pm 0.0397$ & $3.6287 \pm 0.1718$ & $0.7980 \pm 0.0484$ & $4.8706 \pm 0.3406$ \\
PWR & $5000$ & $0.8332 \pm 0.0102$ & $3.4169 \pm 0.0628$ & $0.8297 \pm 0.0044$ & $4.5786 \pm 0.1353$ \\
PWR & $10000$ & $0.8453 \pm 0.0015$ & $3.6416 \pm 0.1806$ & $0.8456 \pm 0.0032$ & $4.4244 \pm 0.2741$ \\
\bottomrule
\end{tabular}%
}
\end{table}

\begin{figure*}[h]
    \centering

    \begin{minipage}[t]{0.49\textwidth}
        \centering
        \includegraphics[width=\linewidth]
        {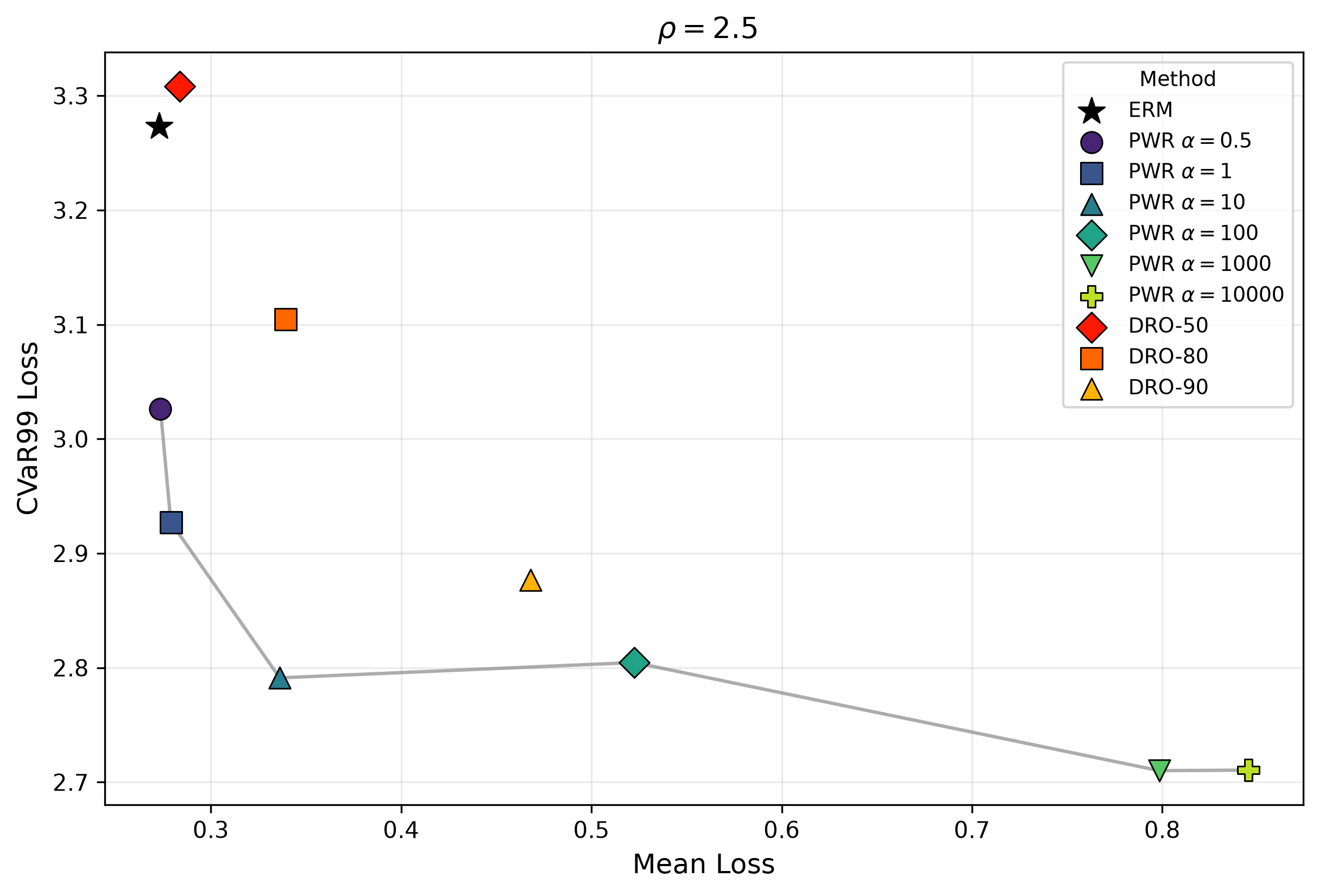}

        \small (a) Train 
    \end{minipage}
    \hfill
    \begin{minipage}[t]{0.49\textwidth}
        \centering
        \includegraphics[width=\linewidth]
        {new_images/utk1_Val_mean_vs_cvar99_l1_slack_2.51.png}

        \small (b) Val
    \end{minipage}

    \caption{
    UTKface mean loss versus $\operatorname{CVaR}_{99}$ for ERM and PWR.
    }
    \label{fig:mean_cvar}
\end{figure*}

\begin{figure*}[t]
    \centering
    \begin{minipage}[t]{0.19\textwidth}
        \centering
        \includegraphics[width=0.72\linewidth]{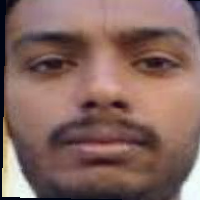}

        \vspace{1mm}

        \includegraphics[width=\linewidth]{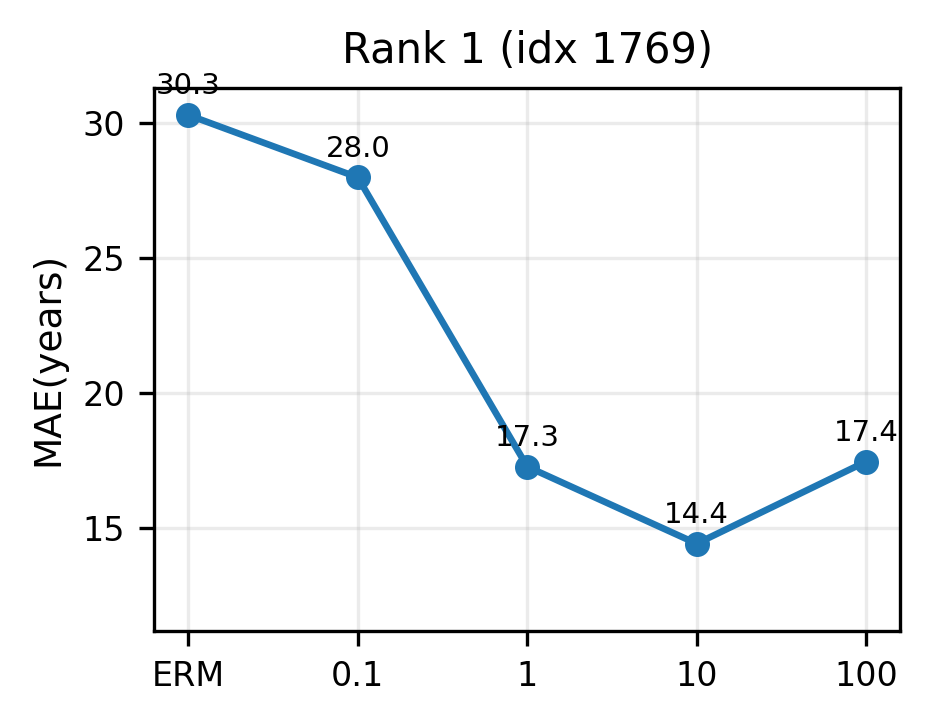}

        \small (a) Rank 1
    \end{minipage}
    \hfill
    \begin{minipage}[t]{0.19\textwidth}
        \centering
        \includegraphics[width=0.72\linewidth]{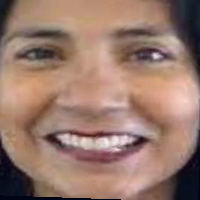}

        \vspace{1mm}

        \includegraphics[width=\linewidth]{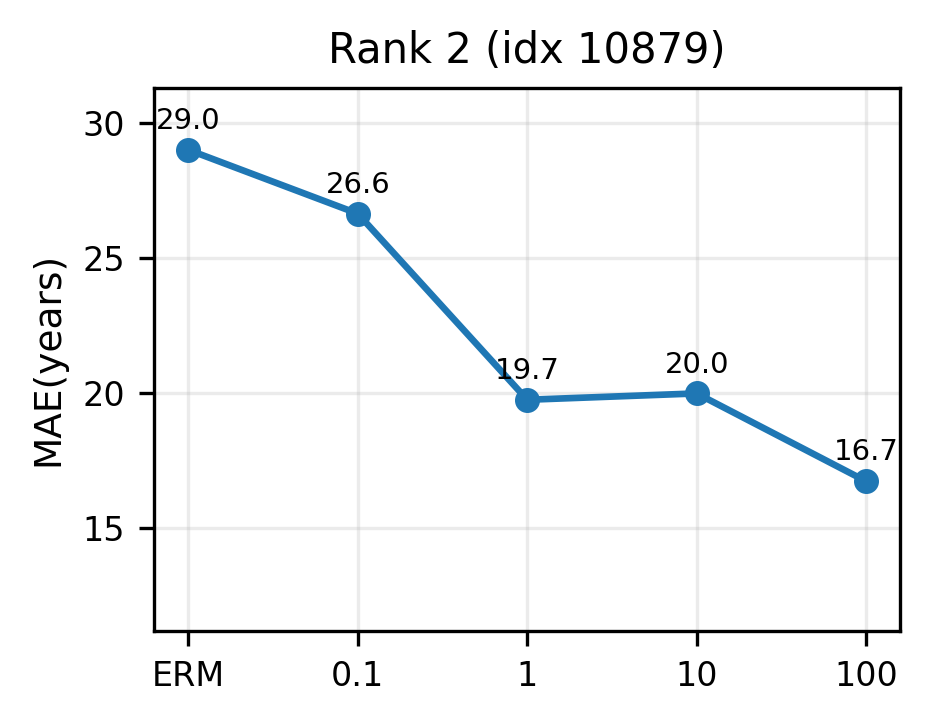}

        \small (b) Rank 2
    \end{minipage}
    \hfill
    \begin{minipage}[t]{0.19\textwidth}
        \centering
        \includegraphics[width=0.72\linewidth]{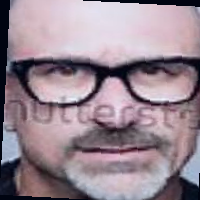}

        \vspace{1mm}

        \includegraphics[width=\linewidth]{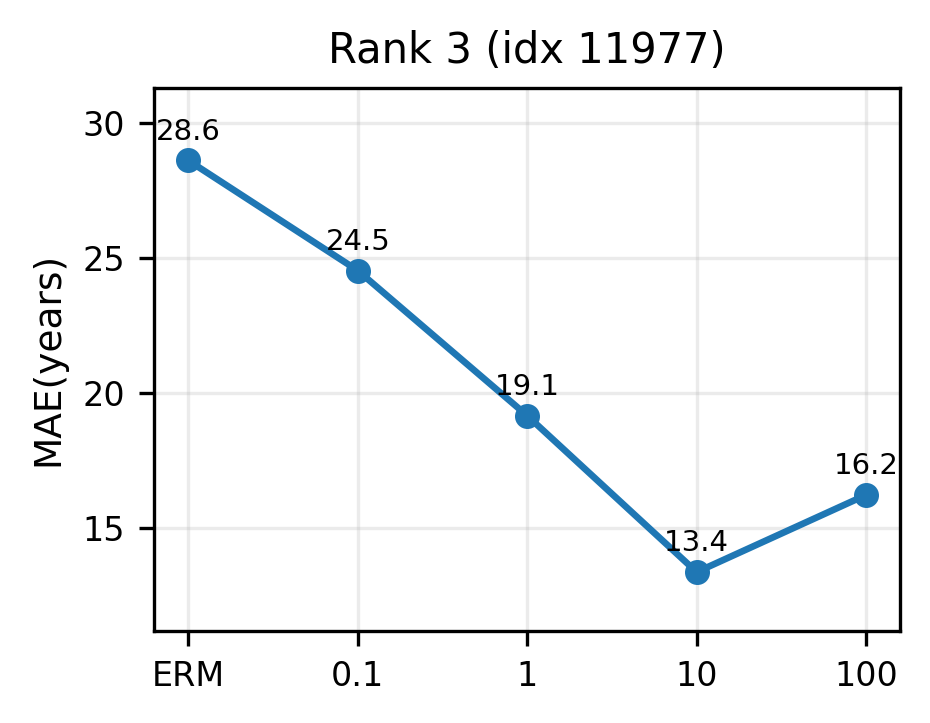}

        \small (c) Rank 3
    \end{minipage}
    \hfill
    \begin{minipage}[t]{0.19\textwidth}
        \centering
        \includegraphics[width=0.72\linewidth]{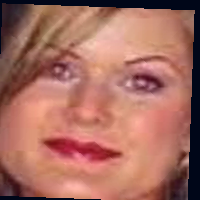}

        \vspace{1mm}

        \includegraphics[width=\linewidth]{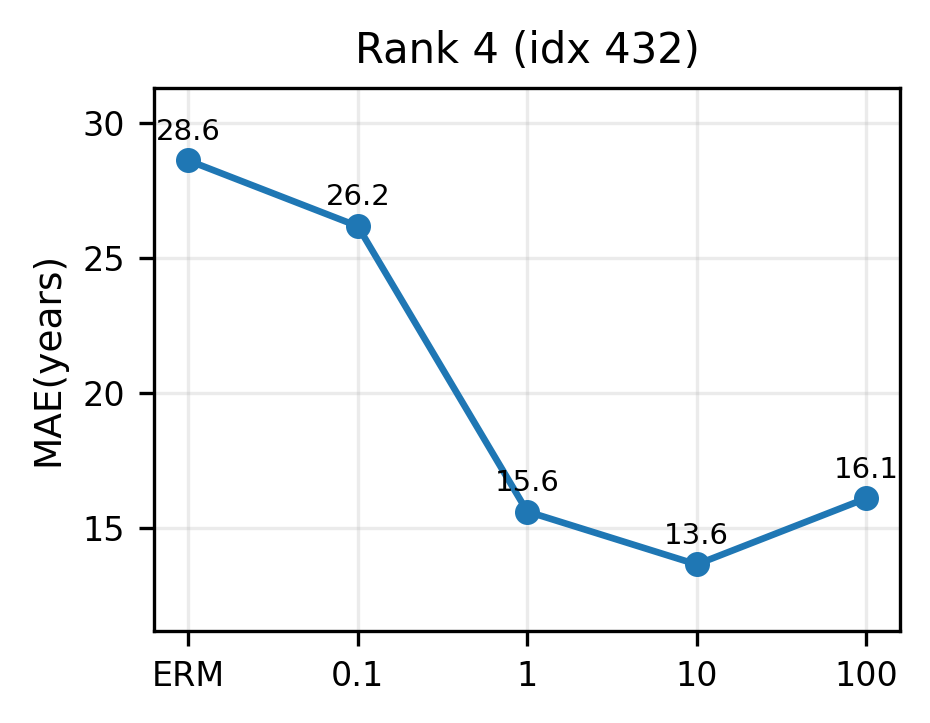}

        \small (d) Rank 4
    \end{minipage}
    \hfill
    \begin{minipage}[t]{0.19\textwidth}
        \centering
        \includegraphics[width=0.72\linewidth]{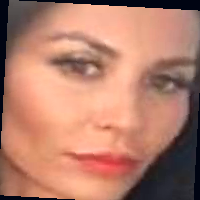}

        \vspace{1mm}

        \includegraphics[width=\linewidth]{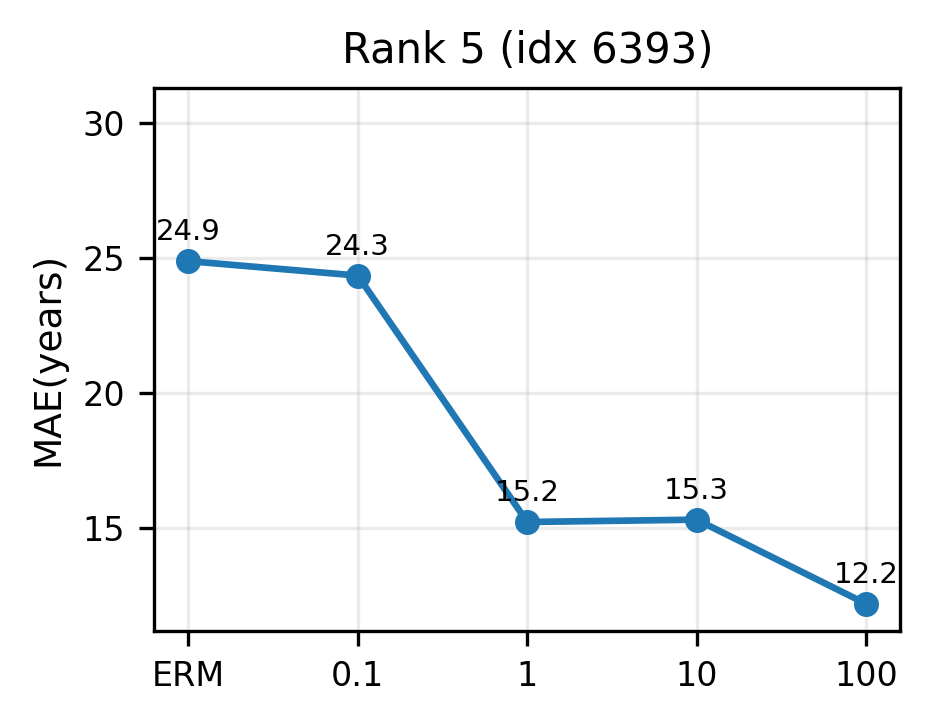}

        \small (e) Rank 5
    \end{minipage}
    \caption{
    Train Absolute age-prediction error, in years, for the five UTKFace training
    samples with the largest loss under ERM.}
    \label{fig:utk_top5_years}
\end{figure*}

Tables~\ref{tab:utk_train_val_loss_metrics_rho_0p2} and~\ref{tab:utk_train_val_loss_metrics_rho_2p5}
report UTKFace results for $\rho = 0.2$ and $\rho = 2.5$. With $\rho = 0.2$, PWR keeps the mean loss
close to ERM for every $\alpha$ and consistently lowers the maximum training loss (7.05-7.84 vs.\ 8.14),
while the maximum validation loss remains comparable to ERM. With $\rho = 2.5$, $\alpha$ controls a
clear trade-off: small values behave like ERM, and as $\alpha$ grows the maximum training loss drops
sharply (from 8.14 to about 3.4--3.6 for $\alpha \geq 100$) and the maximum validation loss falls to
4.42--4.87 for $\alpha \geq 1000$, below all DRO variants, at the cost of a higher mean loss. DRO shows
the same pattern, reducing the tail only by increasing the mean loss. Figure~\ref{fig:mean_cvar}
summarizes this trade-off between mean loss and $\operatorname{CVaR}_{99}$.
Figure~\ref{fig:utk_top5_years} shows the effect on the hardest training samples: for the five samples
with the largest ERM loss, PWR reduces the absolute age error from roughly 25--30 years to about
12--16 years.

%% file: references.bib
@book{vapnik2013nature,
  title={The nature of statistical learning theory},
  author={Vapnik, Vladimir},
  year={2013},
  publisher={Springer science \& business media}
}

@article{chamon2020probably,
  title={Probably approximately correct constrained learning},
  author={Chamon, Luiz and Ribeiro, Alejandro},
  journal={Advances in Neural Information Processing Systems},
  volume={33},
  year={2020}
}

@book{shalev2014understanding,
  title={Understanding machine learning: From theory to algorithms},
  author={Shalev-Shwartz, Shai and Ben-David, Shai},
  year={2014},
  publisher={Cambridge university press}
}

@inproceedings{agarwal2018reductions,
  title={A reductions approach to fair classification},
  author={Agarwal, Alekh and Beygelzimer, Alina and Dud{\'\i}k, Miroslav and Langford, John and Wallach, Hanna},
  booktitle={International Conference on Machine Learning},
  pages={60--69},
  year={2018},
  organization={PMLR}
}

@inproceedings{kearns2018preventing,
  title={Preventing fairness gerrymandering: Auditing and learning for subgroup fairness},
  author={Kearns, Michael and Neel, Seth and Roth, Aaron and Wu, Zhiwei Steven},
  booktitle={International Conference on Machine Learning},
  pages={2564--2572},
  year={2018},
  organization={PMLR}
}

@article{madry2017towards,
  title={Towards deep learning models resistant to adversarial attacks},
  author={Madry, Aleksander and Makelov, Aleksandar and Schmidt, Ludwig and Tsipras, Dimitris and Vladu, Adrian},
  journal={arXiv preprint arXiv:1706.06083},
  year={2017}
}

@inproceedings{achiam2017constrained,
  title={Constrained policy optimization},
  author={Achiam, Joshua and Held, David and Tamar, Aviv and Abbeel, Pieter},
  booktitle={International Conference on Machine Learning},
  pages={22--31},
  year={2017},
  organization={PMLR}
}

@book{boyd2004,
  author    = {Boyd, Stephen and Vandenberghe, Lieven},
  title     = {Convex Optimization},
  publisher = {Cambridge University Press},
  year      = {2004}
}

@misc{zhang2022nearoptimallocalconvergencealternating,
      title={Near-optimal Local Convergence of Alternating Gradient Descent-Ascent for Minimax Optimization}, 
      author={Guodong Zhang and Yuanhao Wang and Laurent Lessard and Roger Grosse},
      year={2022},
      eprint={2102.09468},
      archivePrefix={arXiv},
      primaryClass={cs.LG},
      url={https://arxiv.org/abs/2102.09468}, 
}

@misc{ramirez2025feasiblelearning,
      title={Feasible Learning}, 
      author={Juan Ramirez and Ignacio Hounie and Juan Elenter and Jose Gallego-Posada and Meraj Hashemizadeh and Alejandro Ribeiro and Simon Lacoste-Julien},
      year={2025},
      eprint={2501.14912},
      archivePrefix={arXiv},
      primaryClass={cs.LG},
      url={https://arxiv.org/abs/2501.14912}, 
}

@misc{zhang2017ageprogressionregressionconditionaladversarial,
      title={Age Progression/Regression by Conditional Adversarial Autoencoder}, 
      author={Zhifei Zhang and Yang Song and Hairong Qi},
      year={2017},
      eprint={1702.08423},
      archivePrefix={arXiv},
      primaryClass={cs.CV},
      url={https://arxiv.org/abs/1702.08423}, 
}

@article{beam2018big,
  title={Big data and machine learning in health care},
  author={Beam, Andrew L and Kohane, Isaac S},
  journal={JAMA},
  volume={319},
  number={13},
  pages={1317--1318},
  year={2018}
}

@article{gulshan2016development,
  title={Development and validation of a deep learning algorithm for detection of diabetic retinopathy in retinal fundus photographs},
  author={Gulshan, Varun and others},
  journal={JAMA},
  volume={316},
  number={22},
  pages={2402--2410},
  year={2016}
}

@article{bojarski2016end,
  title={End to end learning for self-driving cars},
  author={Bojarski, Mariusz and others},
  journal={arXiv preprint arXiv:1604.07316},
  year={2016}
}

@inproceedings{ribeiro2016should,
  title={"Why should I trust you?": Explaining the predictions of any classifier},
  author={Ribeiro, Marco Tulio and Singh, Sameer and Guestrin, Carlos},
  booktitle={Proceedings of the 22nd ACM SIGKDD},
  pages={1135--1144},
  year={2016}
}

@book{vapnik2000nature,
  author = {Vapnik, Vladimir Naumovich},
  edition = {Second},
  isbn = {0387987800 9780387987804},
  publisher = {Springer},
  refid = {722568692},
  series = {Statistics for Engineering and Information Science},
  title = {The nature of statistical learning theory},
  url = {https://www.worldcat.org/title/nature-of-statistical-learning-theory/oclc/722568692&referer=brief_results},
  year = 2000
}

@misc{rafailov2024directpreferenceoptimizationlanguage,
      title={Direct Preference Optimization: Your Language Model is Secretly a Reward Model}, 
      author={Rafael Rafailov and Archit Sharma and Eric Mitchell and Stefano Ermon and Christopher D. Manning and Chelsea Finn},
      year={2024},
      eprint={2305.18290},
      archivePrefix={arXiv},
      primaryClass={cs.LG},
      url={https://arxiv.org/abs/2305.18290}, 
}

@misc{hu2021loralowrankadaptationlarge,
      title={LoRA: Low-Rank Adaptation of Large Language Models}, 
      author={Edward J. Hu and Yelong Shen and Phillip Wallis and Zeyuan Allen-Zhu and Yuanzhi Li and Shean Wang and Lu Wang and Weizhu Chen},
      year={2021},
      eprint={2106.09685},
      archivePrefix={arXiv},
      primaryClass={cs.CL},
      url={https://arxiv.org/abs/2106.09685}, 
}

@misc{dettmers2023qloraefficientfinetuningquantized,
      title={QLoRA: Efficient Finetuning of Quantized LLMs}, 
      author={Tim Dettmers and Artidoro Pagnoni and Ari Holtzman and Luke Zettlemoyer},
      year={2023},
      eprint={2305.14314},
      archivePrefix={arXiv},
      primaryClass={cs.LG},
      url={https://arxiv.org/abs/2305.14314}, 
}

@article{Chamon_2023,
   title={Constrained Learning With Non-Convex Losses},
   volume={69},
   ISSN={1557-9654},
   url={http://dx.doi.org/10.1109/TIT.2022.3187948},
   DOI={10.1109/tit.2022.3187948},
   number={3},
   journal={IEEE Transactions on Information Theory},
   publisher={Institute of Electrical and Electronics Engineers (IEEE)},
   author={Chamon, Luiz F. O. and Paternain, Santiago and Calvo-Fullana, Miguel and Ribeiro, Alejandro},
   year={2023},
   month=mar, pages={1739–1760} }

@misc{chamon2021probablyapproximatelycorrectconstrained,
      title={Probably Approximately Correct Constrained Learning}, 
      author={Luiz F. O. Chamon and Alejandro Ribeiro},
      year={2021},
      eprint={2006.05487},
      archivePrefix={arXiv},
      primaryClass={cs.LG},
      url={https://arxiv.org/abs/2006.05487}, 
}

@article{BartlettMendelson2002,
  title={Rademacher and Gaussian complexities: Risk bounds and structural results},
  author={Bartlett, Peter L. and Mendelson, Shahar},
  journal={Journal of Machine Learning Research},
  volume={3},
  pages={463--482},
  year={2002},
  publisher={JMLR.org},
  url={http://www.jmlr.org/papers/v3/bartlett02a.html}
}

@article{gallegoPosada2025cooper,
    author={Gallego-Posada, Jose and Ramirez, Juan and Hashemizadeh, Meraj and Lacoste-Julien, Simon},
    title={{Cooper: A Library for Constrained Optimization in Deep Learning}},
    journal={arXiv preprint arXiv:2504.01212},
    year={2025}
}

@misc{OpenOrca,
  title = {OpenOrca: An Open Dataset of GPT Augmented FLAN Reasoning Traces},
  author = {Wing Lian and Bleys Goodson and Eugene Pentland and Austin Cook and Chanvichet Vong and "Teknium"},
  year = {2023},
  publisher = {HuggingFace},
  journal = {HuggingFace repository},
  howpublished = {\url{https://huggingface.co/datasets/Open-Orca/OpenOrca}},
}

@misc{inteldporca,
  author = {Intel},
  title = {Intel ORCA DPO Pairs},
  howpublished = "\url{https://huggingface.co/datasets/Intel/orca_dpo_pairs}",
  year = {2023}, 
}

@misc{vonwerra2022trl,
  author = {Leandro von Werra and Younes Belkada and Lewis Tunstall and Edward Beeching and Tristan Thrush and Nathan Lambert and Shengyi Huang and Kashif Rasul and Quentin Gallouédec},
  title = {TRL: Transformer Reinforcement Learning},
  year = {2020},
  publisher = {GitHub},
  journal = {GitHub repository},
  howpublished = {\url{https://github.com/huggingface/trl}}
}

@Misc{peft,
  title =        {PEFT: State-of-the-art Parameter-Efficient Fine-Tuning methods},
  author =       {Sourab Mangrulkar and Sylvain Gugger and Lysandre Debut and Younes Belkada and Sayak Paul and Benjamin Bossan},
  howpublished = {\url{https://github.com/huggingface/peft}},
  year =         {2022}
}

@inproceedings{NEURIPS2023_e32349fe,
 author = {Hounie, Ignacio and Ribeiro, Alejandro and Chamon, Luiz F. O.},
 booktitle = {Advances in Neural Information Processing Systems},
 editor = {A. Oh and T. Naumann and A. Globerson and K. Saenko and M. Hardt and S. Levine},
 pages = {71767--71798},
 publisher = {Curran Associates, Inc.},
 title = {Resilient Constrained Learning},
 url = {https://proceedings.neurips.cc/paper_files/paper/2023/file/e32349fe7e3cd4f9ef598c2b7b7a31f4-Paper-Conference.pdf},
 volume = {36},
 year = {2023}
}

@inproceedings{holland2024robust,
  title={Robust variance-regularized risk minimization with concomitant scaling},
  author={Holland, Matthew J.},
  booktitle={Proceedings of The 27th International Conference on Artificial Intelligence and Statistics},
  year={2024}
}

@inproceedings{kim2025generating,
  title={Generating Informative Samples for Risk-Averse Fine-Tuning of Downstream Tasks},
  author={Kim, Heasung and Lee, Taekyun and Kim, Hyeji and De Veciana, Gustavo},
  booktitle={Advances in Neural Information Processing Systems},
  year={2025}
}

@article{paterson2025safety,
  title={Safety assurance of Machine Learning for autonomous systems},
  author={Paterson, Colin and others},
  journal={Reliability Engineering \& System Safety},
  year={2025}
}

@misc{elenter2022lagrangiandualityapproachactive,
      title={A Lagrangian Duality Approach to Active Learning}, 
      author={Juan Elenter and Navid NaderiAlizadeh and Alejandro Ribeiro},
      year={2022},
      eprint={2202.04108},
      archivePrefix={arXiv},
      primaryClass={cs.LG},
      url={https://arxiv.org/abs/2202.04108}, 
}

@misc{stabilityai2023stablelmzephyr,
  author       = {{Stability AI}},
  title        = {{StableLM Zephyr 3B}},
  year         = {2023},
  url          = {https://huggingface.co/stabilityai/stablelm-zephyr-3b},
  howpublished = {Hugging Face model repository}
}

@article{rockafellar2000optimization,
    title   = {Optimization of Conditional Value-at-Risk},
    author  = {Rockafellar, R. Tyrrell and Uryasev, Stanislav},
    journal = {Journal of Risk},
    volume  = {2},
    number  = {3},
    pages   = {21--41},
    year    = {2000}
}

@inproceedings{sagawa2020distributionally,
    title     = {Distributionally Robust Neural Networks for Group Shifts:
                 On the Importance of Regularization for Worst-Case Generalization},
    author    = {Sagawa, Shiori and Koh, Pang Wei and Hashimoto, Tatsunori B.
                 and Liang, Percy},
    booktitle = {International Conference on Learning Representations (ICLR)},
    year      = {2020}
}

@article{duchi2021learning,
    title   = {Learning Models with Uniform Performance via Distributionally
               Robust Optimization},
    author  = {Duchi, John C. and Namkoong, Hongseok},
    journal = {The Annals of Statistics},
    volume  = {49},
    number  = {3},
    pages   = {1378--1406},
    year    = {2021}
}

@inproceedings{levy2020large,
    title     = {Large-Scale Methods for Distributionally Robust Optimization},
    author    = {Levy, Daniel and Carmon, Yair and Duchi, John C. and Sidford, Aaron},
    booktitle = {Advances in Neural Information Processing Systems (NeurIPS)},
    volume    = {33},
    pages     = {8847--8860},
    year      = {2020}
}

@book{luenberger1969optimization,
    author    = {David G. Luenberger},
    title     = {Optimization by Vector Space Methods},
    publisher = {John Wiley \& Sons},
    year      = {1969}
}
